\documentclass[journal]{IEEEtran}
\usepackage{amsmath,amsfonts}
\usepackage{algorithmic}
\usepackage{algorithm}
\usepackage{array}
\usepackage[caption=false,font=normalsize,labelfont=sf,textfont=sf]{subfig}
\usepackage{textcomp}
\usepackage{stfloats}
\usepackage{url}
\usepackage{verbatim}
\usepackage{graphicx}
\usepackage{cite}
\usepackage{booktabs}
\usepackage{multirow}
\usepackage{array}
\usepackage{siunitx, physics}
\usepackage{gensymb}
\usepackage{pifont}%
\usepackage[pdftex,
    colorlinks=true,
    linkcolor=blue,
    citecolor=blue,
    urlcolor=blue,
    bookmarksopen=true,
    bookmarksnumbered=true,
    pdfhighlight=/O,
    pdffitwindow=true,
]{hyperref}
\usepackage{cleveref}
\Crefname{figure}{Fig.}{Figs.}
\usepackage{float}      %
\usepackage{placeins}   %
\usepackage{acro}
\DeclareAcronym{PnP}{short = PnP, long = perspective-$n$-point}
\DeclareAcronym{USM}{short = USM, long = unified spherical model}
\DeclareAcronym{MLP}{short = MLP, long = multilayer perceptron}
\DeclareAcronym{MAE}{short = MAE, long = mean absolute error}
\DeclareAcronym{SAM}{short = SAM, long = Segment Anything Model}
\DeclareAcronym{DBSCAN}{short = DBSCAN, long = density-based spatial clustering of applications with noise}
\DeclareAcronym{ASIL}{short = ASIL, long = automotive safety integrity level}
\DeclareAcronym{WSD}{short = WSD, long = warmup-stable-decay}
\DeclareAcronym{SWAG}{short = SWAG, long = Supervised Weakly through hashtAGs}
\DeclareAcronym{ODD}{
  short = ODD ,
  long  = operational design domain
}
\DeclareAcronym{XAI}{
  short = XAI,
  long  = explainable artificial intelligence
}
\DeclareAcronym{CNN}{
  short = CNN,
  long  = convolutional neural network
}
\DeclareAcronym{ViT}{
  short = ViT,
  long  = Vision Transformer
}
\DeclareAcronym{AI}{
  short = AI,
  long  = artificial intelligence
}
\DeclareAcronym{LiDAR}{
  short = LiDAR,
  long  = Light Detection and Ranging
}
\DeclareAcronym{GPS}{
  short = GPS,
  long  = Global Positioning System
}
\DeclareAcronym{RGB}{
  short = RGB,
  long  = Red Green Blue
}
\DeclareAcronym{FOV}{
  short = FoV,
  long  = field of view
}

\usepackage[expansion=true,protrusion=true,stretch=15,shrink=25,step=5]{microtype}
\begin{document}
\bstctlcite{shortlists}

\title{Towards Generalizable and Explainable End-to-End Sensor Self-Calibration for Safer Vehicle Perception}

\author{Arya Rachman, Jürgen Seiler, and André Kaup
\thanks{The authors are with the Chair of Multimedia Communications and Signal Processing, Friedrich-Alexander-Universität Erlangen-Nürnberg (FAU), Erlangen, Germany (e-mail: arya.rachman@fau.de, juergen.seiler@fau.de, andre.kaup@fau.de).}%
}

\markboth{CaLiCaNet-T}%
{Rachman \MakeLowercase{\textit{et al.}}: Towards Generalizable and Explainable End-to-End Sensor Self-Calibration for Safer Vehicle Perception}

\IEEEaftertitletext{\vspace{-18pt}}
\maketitle
\tolerance=1000\hyphenpenalty=35\doublehyphendemerits=8000
\frenchspacing
\setlength{\abovedisplayskip}{4pt plus 1.5pt minus 1pt}
\setlength{\belowdisplayskip}{4pt plus 1.5pt minus 1pt}
\setlength{\abovedisplayshortskip}{2pt plus 1pt}
\setlength{\belowdisplayshortskip}{4pt plus 1pt minus 1pt}

\begin{abstract}
Vehicle perception sensors require accurate calibration for multi-modal sensor fusion. In practice, such sensors undergo end-of-line calibration. However, mechanical displacement, vibration, and temperature variations can affect their calibration during vehicle operation. Therefore, we consider continuous self-calibration under natural driving conditions. State-of-the-art methods often rely on deep learning, but the training domain can limit their generalization
 capability. Modeling the risk of such black-box algorithms in terms of a vehicle's \acl{ODD} remains an open question. We propose CaLiCaNet-T, an end-to-end camera--LiDAR self-calibration network using Siamese \aclp{ViT} and cross-modal attention to jointly estimate intrinsic and extrinsic corrections. We make explainability a design objective alongside calibration accuracy by explicitly supervising camera--LiDAR patch correspondences. Over 12,469 validation windows (KITTI, Waymo, nuScenes), we obtain mean absolute errors of $0.169^\circ$ and 1.15~cm per axis and a mean LiDAR reprojection error of 20.99~px. For the focal lengths and principal point, the average error is 0.64\%. Compared to dataset-specific networks trained on the same number of samples per dataset, the combined network reduces mean rotation error by 7.6\% to 35.0\% and mean translation error by 12.8\% to 31.1\%. %
 Coherence refinement reduces yaw error from $0.472^\circ$ to $0.228^\circ$ on six Waymo segments with unseen sensor rigs. On PandaSet, zero-shot calibration achieves sub-degree rotation accuracy ($0.886^\circ$). After ten epochs of fine-tuning, we obtain $0.088^\circ$ and 1.49~cm per axis. For extrinsic-only calibration, we obtain lower reprojection errors than BEVCalib on KITTI and nuScenes.
 Finally, post-hoc attribution shows which camera--LiDAR regions contribute to individual calibration predictions.
\end{abstract}
\acreset{ODD}\acreset{ViT}


\begin{figure}[!t]
    \centering
    \includegraphics[width=.925\columnwidth]{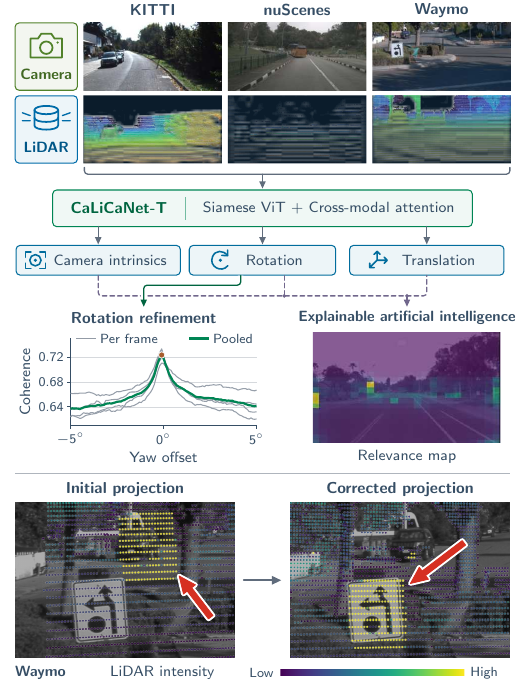}
    \caption{Generalizable and Explainable Self-Calibration. We train CaLiCaNet-T on the three datasets shown above. Each gray curve shows the camera--LiDAR coherence for one of four frames from the same recording. We use the peak of the pooled curve to refine yaw. We compute relevance maps for all three branches (dashed lines). The example shows which image regions contribute to the per-frame rotation estimate. The colors indicate depth in the upper LiDAR projections and return intensity in the lower ones, where the yellow points align with the traffic sign after correction.}
    \label{fig:front_image}
\end{figure}

\section{Introduction}
\baselineskip=11.6pt
\spaceskip=.24em plus .12em minus .10em\relax

\IEEEPARstart{C}{}alibration of vehicle perception sensors is important, but this truism does not lend itself to a clear boundary for calibration quality requirements and optimal calibration strategies. Notwithstanding, calibration of a vehicle sensor system is a critical component of the perception system for intelligent vehicles and other transport infrastructure. To execute complex dynamic driving tasks, the vehicle needs to sense the environment in high fidelity. Therefore, modern vehicles are equipped with multi-modal sensor systems\cite{Kiraz2024}, such as cameras, LiDAR, and radar. Moreover, to fuse multiple sensor outputs, intrinsic calibration of each perception sensor and extrinsic calibration between sensors are needed. For instance, an error in the extrinsic calibration between the camera and LiDAR can result in the LiDAR points corresponding to a traffic sign being projected outside the sign in the camera image (see Fig.~\ref{fig:front_image}).

Sensor uncertainties aside, the environment in which the vehicle operates is inherently dynamic, and the sensor setup between different vehicles can be different. Physical changes (e.g., temperature and vibration) affect the sensor's calibration parameters. The question then arises how long an end-of-line calibration remains valid throughout the vehicle's lifetime. There is also the question of how calibration quality affects perception within the vehicle's \ac{ODD}. For example, highway driving and dense urban driving place different demands on perception. This raises the question of how much calibration error can be tolerated under each set of operating conditions. These questions have not been fully addressed by the state of the art.

To address the open questions, we first delineate the multi-modal perception sensor calibration problem to the calibration of passive imaging sensors (e.g., a monocular camera) and 3D ranging sensors that are capable of generating point cloud measurements, such as LiDAR and high-resolution radar. 

We specifically focus on targetless calibration methods\cite{Nagy2019a, Liu2021} that model the ``target'' directly from the environment. When a targetless method is combined with deep learning, it can achieve an accuracy comparable to that of classical pattern-based methods, as we have shown for intrinsic camera calibration on KITTI\cite{Rachman2023CaLiCa}.

However, the use of deep learning-based methods solves one problem but opens another: networks are often trained on a specific dataset and therefore are not necessarily able to generalize to other datasets. This is especially problematic, as the sensor setup between autonomous vehicles is not standardized and cannot be reliably represented by a single dataset: can a single self-calibration network trained on multiple datasets achieve accuracy comparable to that of dataset-specific networks?

Additionally, deep learning-based algorithms typically behave like black-box models, providing little insight into why a given prediction is made. This opacity makes it hard to diagnose failures and complicates safety certification and the industrial homologation process. To address this issue, we use \ac{XAI}\cite{BarredoArrieta2020}. XAI aims to make machine learning models more interpretable and transparent. 

Finally, a low calibration error alone does not tell us which features of the camera image and LiDAR point cloud contribute to the estimation of each calibration parameter. To make the correspondences between camera and LiDAR patches explicit, we supervise the cross-modal attention during training. We use parameter-specific attribution to visualize which features contribute to each prediction. For instance, the absence of such features could lead to a miscalibration that degrades the detection of traffic signs and results in a hazardous event. The ability to identify and understand this kind of degradation is critical in the development of safety-critical software and the determination of its \ac{ASIL} as defined in the functional safety standard ISO~26262-3\cite{ISO26262Part3}.

This paper aims to address the previously discussed gaps with the following main contributions:

\begin{enumerate}\setlength{\itemsep}{1pt}
    \item We propose CaLiCaNet-T (Camera LiDAR Calibration Network with Transformers), an end-to-end network that uses Siamese \acp{ViT} to extract camera and LiDAR features and estimates intrinsic, rotation, and translation corrections with three cross-attention branches.
    \item We develop a network that learns camera--LiDAR patch correspondences and introduce a parameter-specific attribution method that visualizes which camera and LiDAR regions contribute to each calibration prediction.
    \item We improve the rotation accuracy of end-to-end self-calibration by exploiting camera--LiDAR coherence across multiple frames for geometric refinement.
    \item We achieve accurate cross-domain calibration with CaLiCaNet-T on KITTI, nuScenes, and Waymo and obtain extrinsic-only calibration accuracy comparable to state-of-the-art methods. On the unseen PandaSet dataset, the combined network reduces the rotation error in a zero-shot setting and both the rotation and translation errors after fine-tuning.
    \item We release a framework for generating a large-scale, cross-domain autonomous driving dataset and evaluating self-calibration methods on it, together with the CaLiCaNet-T source code, trained weights, and evaluation code.

\end{enumerate}

\section{Related Work}

\subsection{Multi-modal Self-Calibration of Perception Sensors}

Modality-wise, a common arrangement for obstacle detection consists of ranging sensors and imaging sensors\cite{Matos2024}. The LiDAR--camera pairing has emerged as the predominant high-resolution sensor configuration in the research field due to its complementary sensing capabilities (cameras providing rich texture and color information while LiDAR delivers precise spatial measurements).

To calibrate a multi-modal perception sensor pair, static calibration based on a checkerboard-like target in a workshop-like setup is an industrial practice\cite{Salvi2002}. However, static target-based calibration cannot address calibration drift during active vehicle operation, and therefore targetless or self-calibration methods have been proposed in prior work\cite{Nagy2019a, Liu2021}. Here, the static target is replaced by environment features. Robustness is a key challenge, as the use of non-static features in dynamic environments is often marred by reproducibility problems.

Deep learning-based self-calibration methods\cite{An2024} have been proposed to address the robustness problem of self-calibration. The generalization capability of such methods, however, is largely dependent on the diversity of the training data. Recent works\cite{Xiao2023,Cao2024,Tan2024a} have shown that deep learning-based methods are capable of producing high-accuracy calibration when tested on the KITTI dataset\cite{Geiger2013}. Furthermore, in our previous work\cite{Rachman2022}, we performed back-to-back testing of static calibration and self-calibration of the camera intrinsics, which yielded numerically close and visually indistinguishable results.

Here, we distinguish between three calibration tasks.

\subsubsection{Intrinsic Calibration}

Intrinsic calibration determines sensor-specific parameters such as a camera's focal lengths, principal point, and lens distortion parameters or the azimuth, elevation, and distance corrections of individual LiDAR beams.

DeepFocal\cite{Workman2015} estimates focal length without modeling lens distortion, DeepCalib\cite{Bogdan2018} estimates both from a single image, and DeepPTZ\cite{Zhang2020} additionally estimates relative rotation from an image pair. Prior camera models often assume square pixels and a centered principal point~\cite{Bogdan2018,Zhang2020}.

Velodyne uses dual-point factory calibration for the HDL-64E S2 and specifies a range accuracy below $2$~cm ($1\sigma$)\cite{Velodyne2012}, which we consider sufficient as a depth reference\cite{Geiger2013,Geiger2012KITTI}. Of the three training datasets, only KITTI\cite{KITTIRaw} provides per-laser distance corrections. We therefore limit intrinsic self-calibration to the camera and leave the effect of LiDAR range errors on translation accuracy for future work.

\subsubsection{Extrinsic Calibration}
Extrinsic calibration determines the relative rotation and translation between the camera and LiDAR coordinate frames. For extrinsic self-calibration, Nagy et al.~\cite{Nagy2019} use Structure-from-Motion, whereas SemAlign~\cite{Liu2021} and Calib-Anything~\cite{Luo2023a} make use of semantic and instance segmentation, respectively. However, in a dynamic environment, the same calibration features are not necessarily available from one drive to another.

LCCNet~\cite{Lv2021} uses a cost volume to correlate features extracted from the camera image and the projected LiDAR point cloud, whereas BEVCalib~\cite{Yuan2025} fuses the camera and LiDAR features in a common bird's-eye view. DST-Calib~\cite{Huang2026DSTCalib} constructs a difference map by comparing the estimated camera depth with the projected LiDAR depth. CMRNext~\cite{Cattaneo2025CMRNext} estimates point--pixel correspondences by means of optical flow and subsequently solves the \ac{PnP} problem. However, the residual yaw error is larger compared to the other axes, as reported for LCCNet~\cite{Lv2021}, for CMRNext and MDPCalib in~\cite{Bultmann2026}, and for CalibDepth in~\cite{Xiao2023}.

\subsubsection{End-to-End Self-Calibration}
The vast majority of LiDAR--camera extrinsic calibration methods assume that the intrinsics are known a priori, accurate, and fixed~\cite{Yan2023,Lv2021,Xiao2023,Yuan2025}. However, this assumption is not always true, as the intrinsic parameters can change due to temperature, vibration, and other factors. Inaccurate intrinsic values can lead to suboptimal extrinsic values.

To address this problem, end-to-end calibration methods estimate both intrinsic and extrinsic parameters simultaneously. The same principle can be applied in a static setting (see\cite{Yan2023}), as well as in self-calibration as shown in our previous work\cite{Rachman2023CaLiCa}. Recently, Bultmann et al.~\cite{Bultmann2026} also proposed a targetless approach, which jointly optimizes the intrinsic and extrinsic parameters using pixel--point correspondences from 100 frame pairs. In this work, we instead predict the corrections directly from four frame pairs and additionally trace each prediction back to individual camera and LiDAR patches.

\newlength{\beforeDomainSkip}\setlength{\beforeDomainSkip}{\textfloatsep}
\setlength{\textfloatsep}{11pt plus 1pt minus 1pt}
\begin{table}[!t]
\caption{Differences in domain between the four datasets.}
\label{tab:dataset_comparison}
\newcommand{\sensorview}[1]{%
  \ensuremath{\vcenter{\hbox{\includegraphics[width=47bp]{fig/domain-comparison/#1}}}}}
\newcommand{\camangle}[1]{\includegraphics[width=42bp,height=23bp]{fig/domain-comparison/cam-#1.pdf}}
\newcommand{\lidarangle}[1]{\includegraphics[width=31bp,height=22bp]{fig/domain-comparison/lidar-#1.pdf}}
\centering
\footnotesize
\setlength{\tabcolsep}{0pt}
\renewcommand{\arraystretch}{1.045}
\setlength{\aboverulesep}{2.35pt}\setlength{\belowrulesep}{2.45pt}
\newcommand{\sensorlabel}[1]{\ensuremath{\vcenter{\hbox{\shortstack[l]{#1}}}}}
\newcommand{\anglepair}[2]{\ensuremath{\vcenter{\hbox{\shortstack[c]{#1\\[.4pt]#2}}}}}
\begin{tabular*}{\columnwidth}{@{\extracolsep{\fill}}lcccc@{}}
\toprule
Dataset & \textbf{KITTI} & \textbf{nuScenes} & \textbf{Waymo} & \textbf{PandaSet} \\
\midrule
\sensorlabel{Camera\\image} & \sensorview{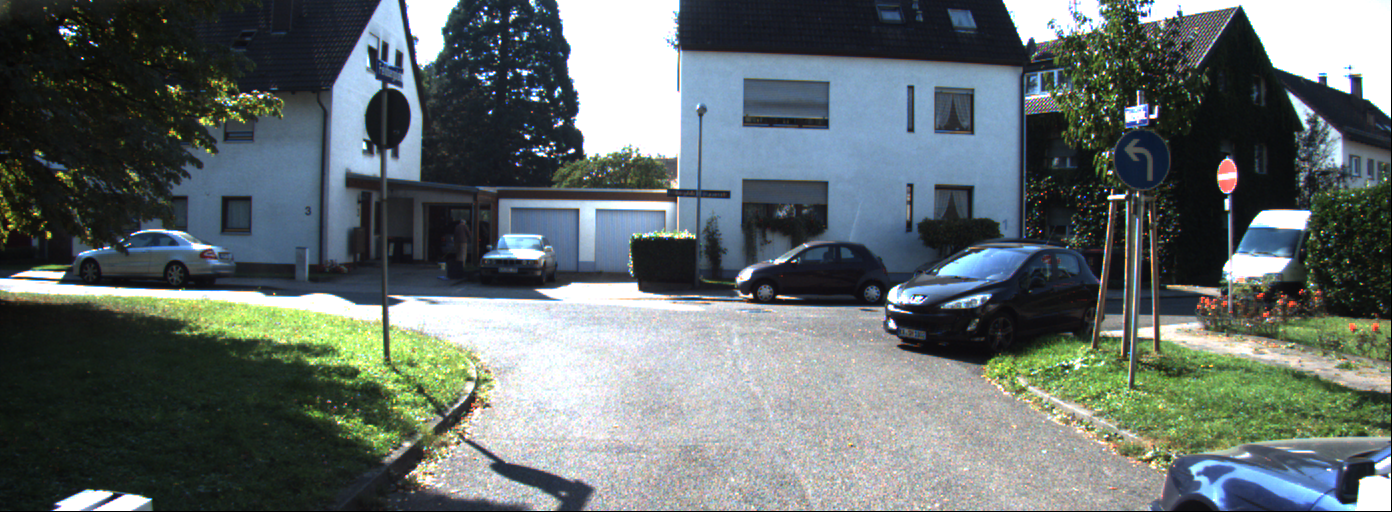} & \sensorview{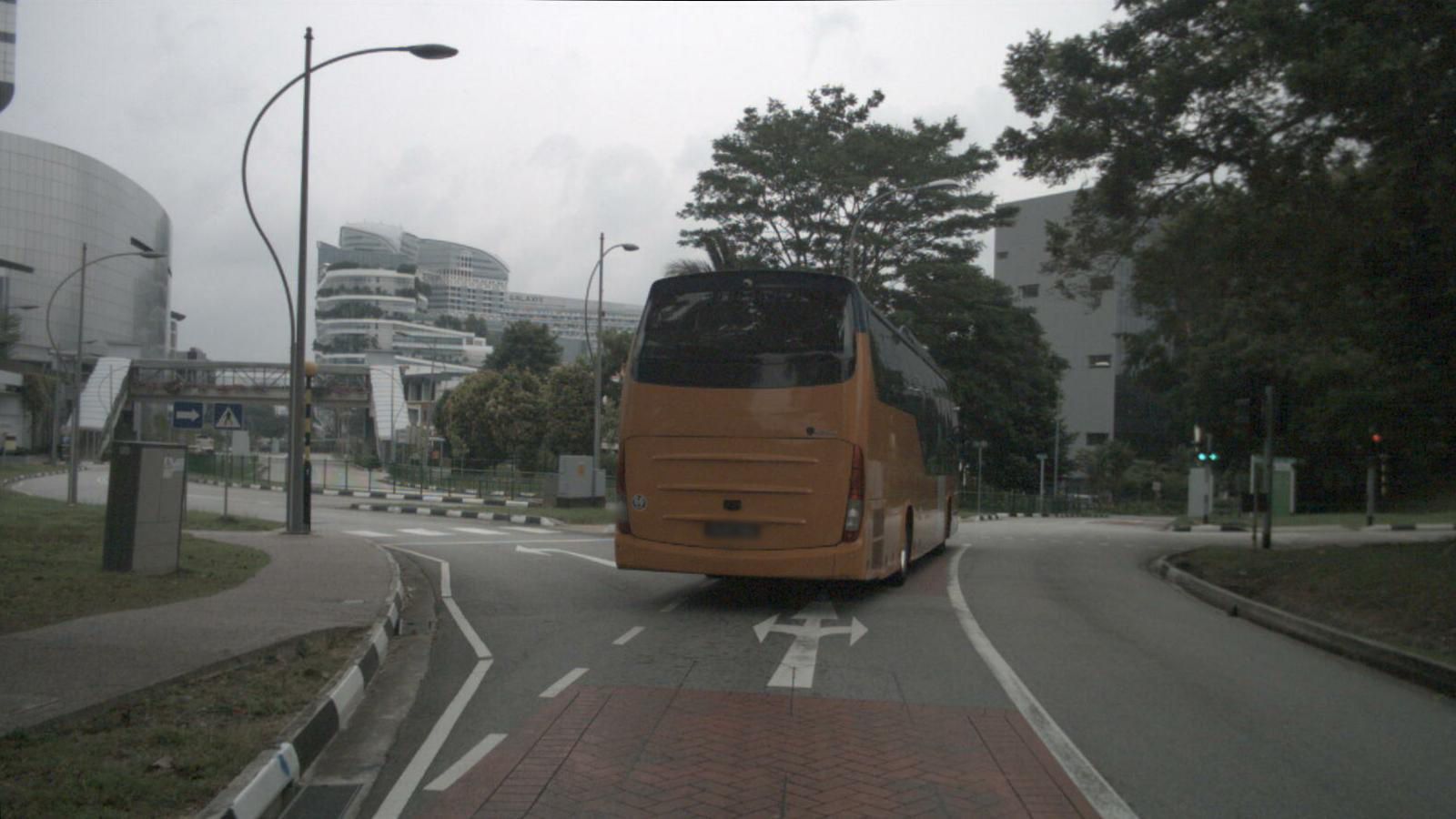} & \sensorview{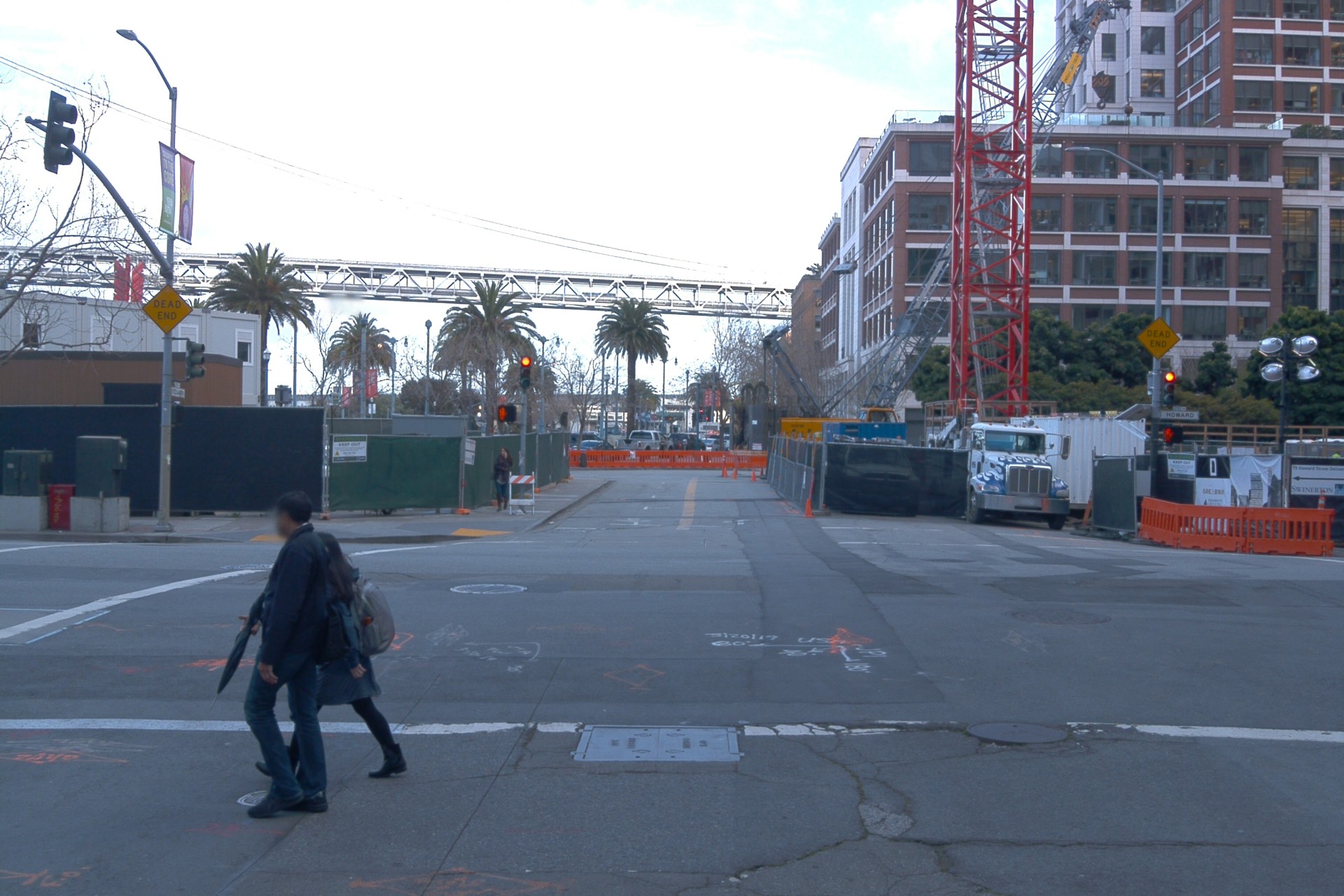} & \sensorview{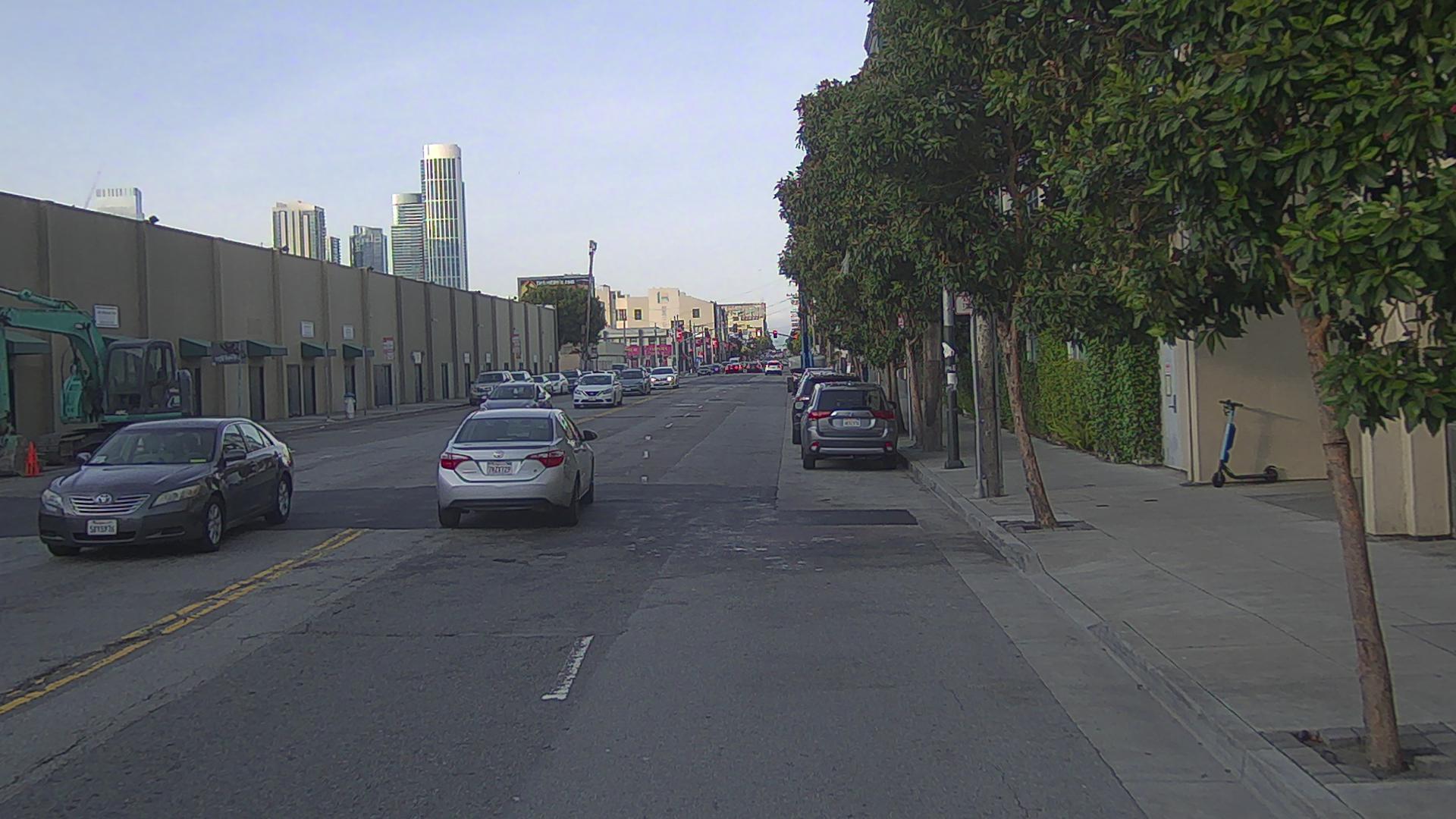} \\[1pt]
City (example) & Karlsruhe & Singapore & San Francisco & San Francisco \\
\midrule
\sensorlabel{LiDAR\\projection} & \sensorview{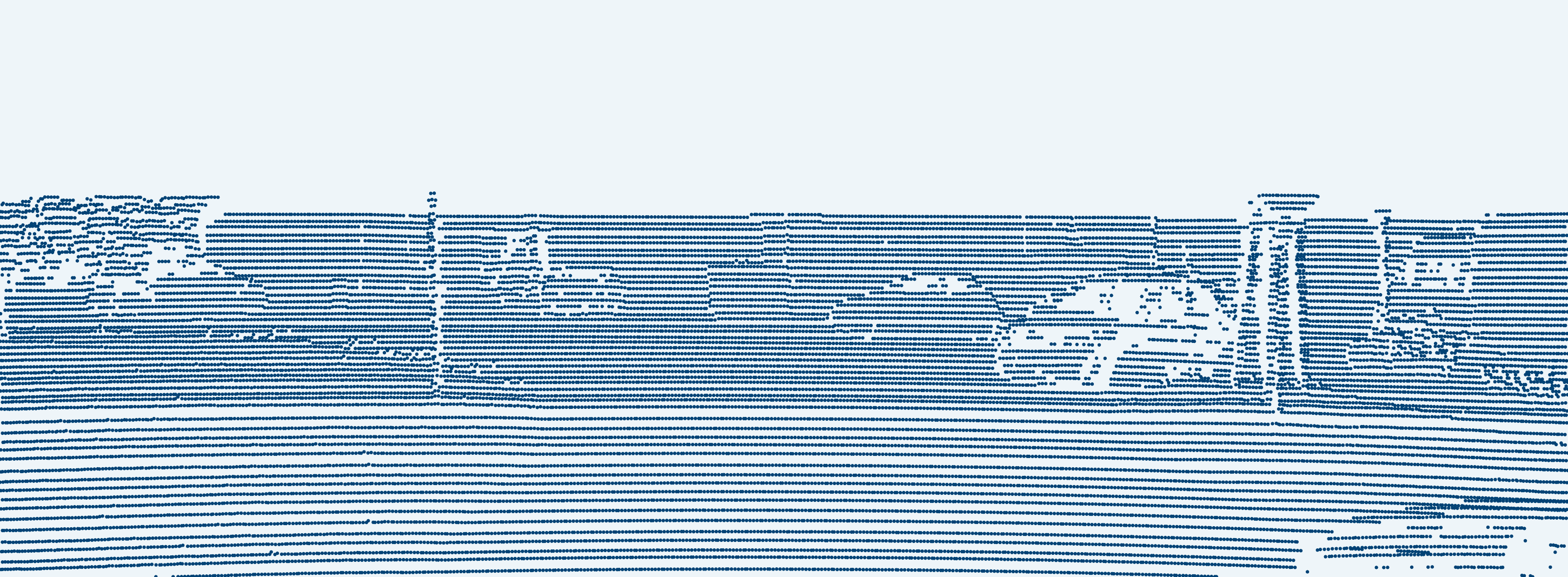} & \sensorview{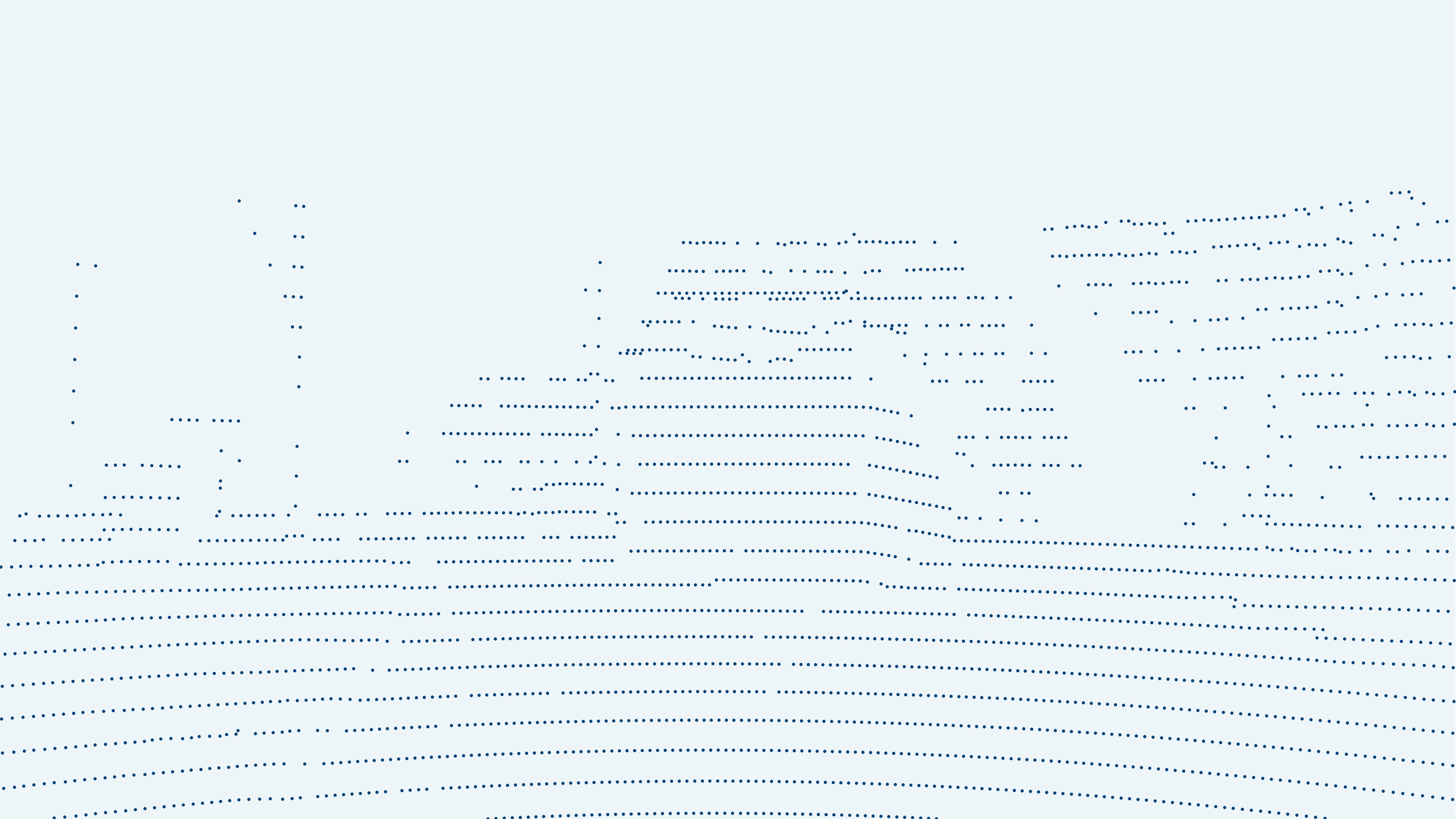} & \sensorview{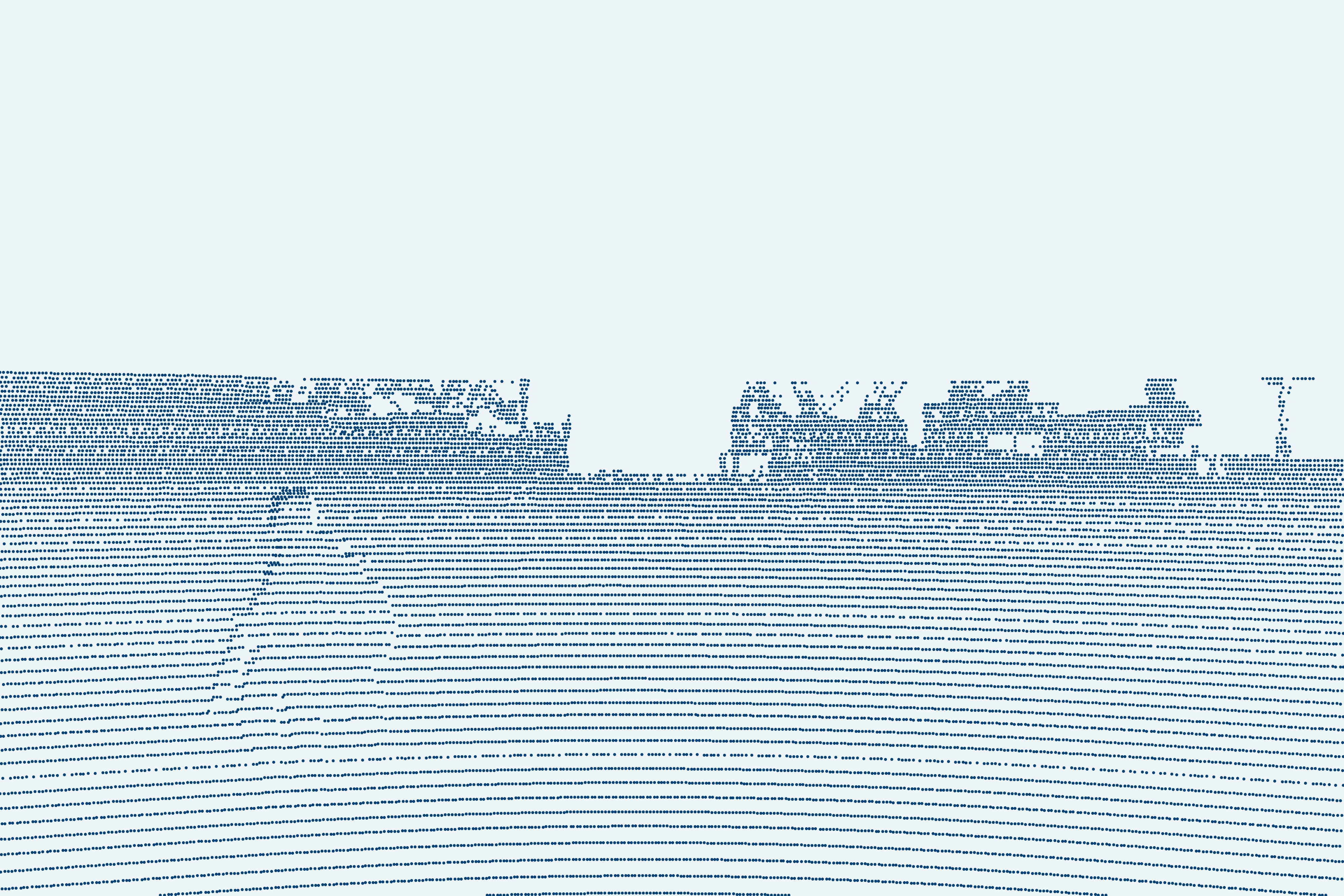} & \sensorview{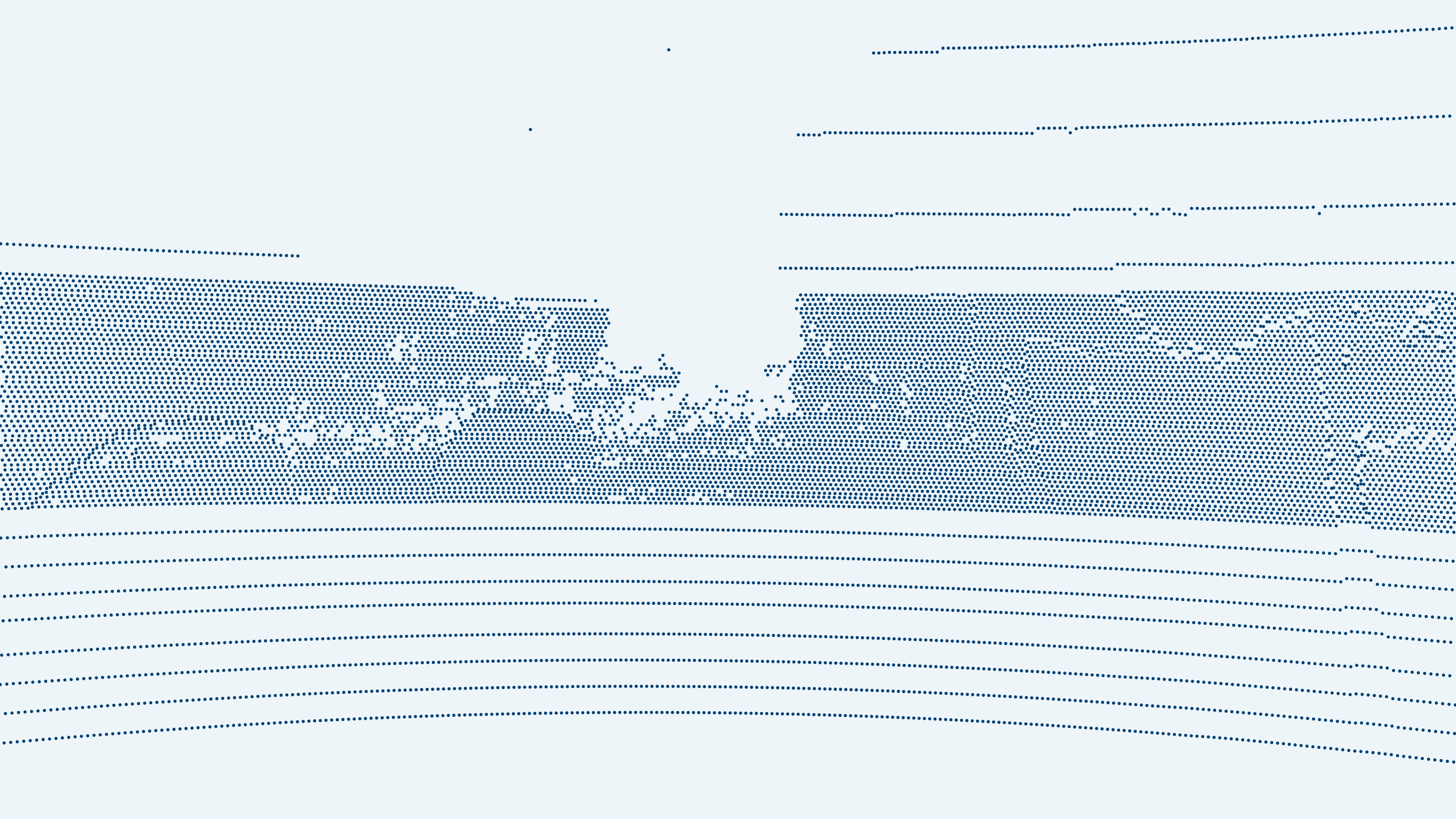} \\
\midrule
Camera [px] & $1392\times512$ & $1600\times900$ & $1920\times1280$ & $1920\times1080$ \\[1.6pt]
\sensorlabel{Nominal\\horizontal\\field of view} & \anglepair{$\mathord{\sim}\ang{90}$}{\camangle{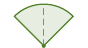}} & \anglepair{$\mathord{\sim}\ang{70}$}{\camangle{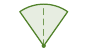}} & \anglepair{$\mathord{\sim}\ang{52}$}{\camangle{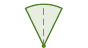}} & \anglepair{$\mathord{\sim}\ang{50}$}{\camangle{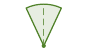}} \\
\midrule
LiDAR & 64 layers & 32 layers & 64 layers & 64 layers \\[1.6pt]
\sensorlabel{Vertical\\\acl{FOV}} & \anglepair{$\ang{26.8}\;@\;\mathord{\sim}\ang{0.4}$}{\lidarangle{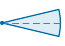}} & \anglepair{$\ang{41.3}\;@\;\ang{1.33}$}{\lidarangle{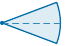}} & \anglepair{$\ang{20}\;@\;\mathord{\sim}\ang{0.3}$}{\lidarangle{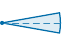}} & \anglepair{$\ang{40}\;@\;\mathord{\geq}\ang{0.167}$}{\lidarangle{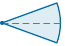}} \\
\midrule
Illumination & Daytime & Daytime & Daytime & Daytime \\
& & Nighttime & Nighttime & Nighttime \\
& & Dusk/Dawn & Dusk/Dawn &  \\
\midrule
Frames (train) & 42,606 & 28,130 & 158,081 & 0 \\
\sensorlabel{Frames\\(fine-tuning)} & --- & --- & --- & 5,113 \\
Frames (val) & 4,539 & 6,019 & 39,987 & 3,068 \\
\bottomrule
\end{tabular*}
\end{table}

\subsection{Autonomous Driving Dataset}

The performance of deep learning-based methods is highly dependent on the domain in which the algorithm is trained. Wang et al.\cite{Wang2020}, for example, demonstrated a drop in 3D object detection performance when PointRCNN was trained on KITTI and evaluated on Waymo. The domain difference can be modeled by the difference in the distribution of certain features, for example, the road object dimension, object location relative to the sensor mounting position, or even the outdoor illumination level in relation to the camera exposure speed. This problem is broadly referred to as the domain shift problem.

Currently, KITTI\cite{Geiger2013} is widely used to train and evaluate automotive self-calibration methods. The choice of prior works potentially limits the generalization of the self-calibration methods for general use, as the KITTI dataset is recorded in a specific geographic area (Germany) and with a specific sensor setup. The effect of domain shift has also been investigated in downstream perception tasks, such as object detection\cite{Zheng2023}.

Larger-scale datasets are available, such as Waymo \cite{Sun2020a} and nuScenes \cite{Caesar2020b}. PandaSet~\cite{Xiao2021PandaSet} comprises daytime and nighttime driving scenes recorded in California. \Cref{tab:dataset_comparison} compares the geographic areas, sensor setups, illumination conditions, and numbers of frames of the four datasets. For 3D object detection, Wang et al.\cite{Wang2020} investigated the effect of differences in object dimensions, whereas Wei et al.\cite{Wei2022} investigated the effect of the LiDAR angular resolution. While KITTI remains the predominant dataset for LiDAR--camera self-calibration, more recent works also consider nuScenes, albeit with separate training for each dataset~\cite{Yuan2025}, or combine KITTI with Argoverse and PandaSet for training~\cite{Cattaneo2025CMRNext, Bultmann2026}. The question then arises how a single end-to-end self-calibration network trained on multiple datasets compares to dataset-specific networks.

\subsection{Transformer-based Self-Calibration}
In the context of LiDAR--camera calibration, extracting coherent features from both of these sources and aligning them are the crux of the problem. By means of cross-attention, a transformer can correlate these features even when the LiDAR points are projected onto the wrong image patches. For the same translation error, Bai et al.\cite{Bai2022TransFusion} observed a smaller decrease in mean average precision for 3D object detection with TransFusion compared to point-wise concatenation.

The use of a transformer-based architecture for self-calibration is a relatively novel approach. In CalibFormer\cite{Xiao2023}, the authors first correlate the LiDAR and camera features and subsequently use a transformer to estimate the extrinsic parameters from the correlation map. In DPCalib~\cite{Cao2024}, cross-attention is employed to correlate features extracted from the estimated camera depth map and the projected LiDAR point cloud. For extrinsic calibration, Cipelli et al.~\cite{Cipelli2026} supervise the cross-attention between LiDAR and camera features using point-to-pixel correspondences.

Although CalibFormer and DPCalib achieve high calibration accuracy, both were trained using KITTI data and estimate extrinsic calibration parameters\cite{Xiao2023,Cao2024}. It therefore remains unclear how well such architectures perform across different domains and whether they can also estimate intrinsic calibration parameters.

\subsection{Explainable Artificial Intelligence}
For \acp{CNN}, Grad-CAM~\cite{Selvaraju2019} and the approach proposed by An and Joe~\cite{An2022a} visualize the image regions contributing to a given prediction. For multi-modal transformers, Chefer et al.~\cite{Chefer2021MM} propose propagating relevance through the self-attention and cross-attention layers.

Unlike other more mainstream applications, such as classification and object detection, the use of such visualization tools for self-calibration has not been widely implemented. Attention-map visualization has been used to investigate feature representations in camera calibration, for example, in MSCC\cite{Song2024MSCC}. For LiDAR--camera self-calibration, post-hoc attribution can complement correspondence analysis by investigating the input regions associated with individual calibration predictions.

\section{Generalizable E2E Self-Calibration Framework}

\subsection{Problem Description}

\begin{figure}[!t]
\centering
\includegraphics[width=\columnwidth]{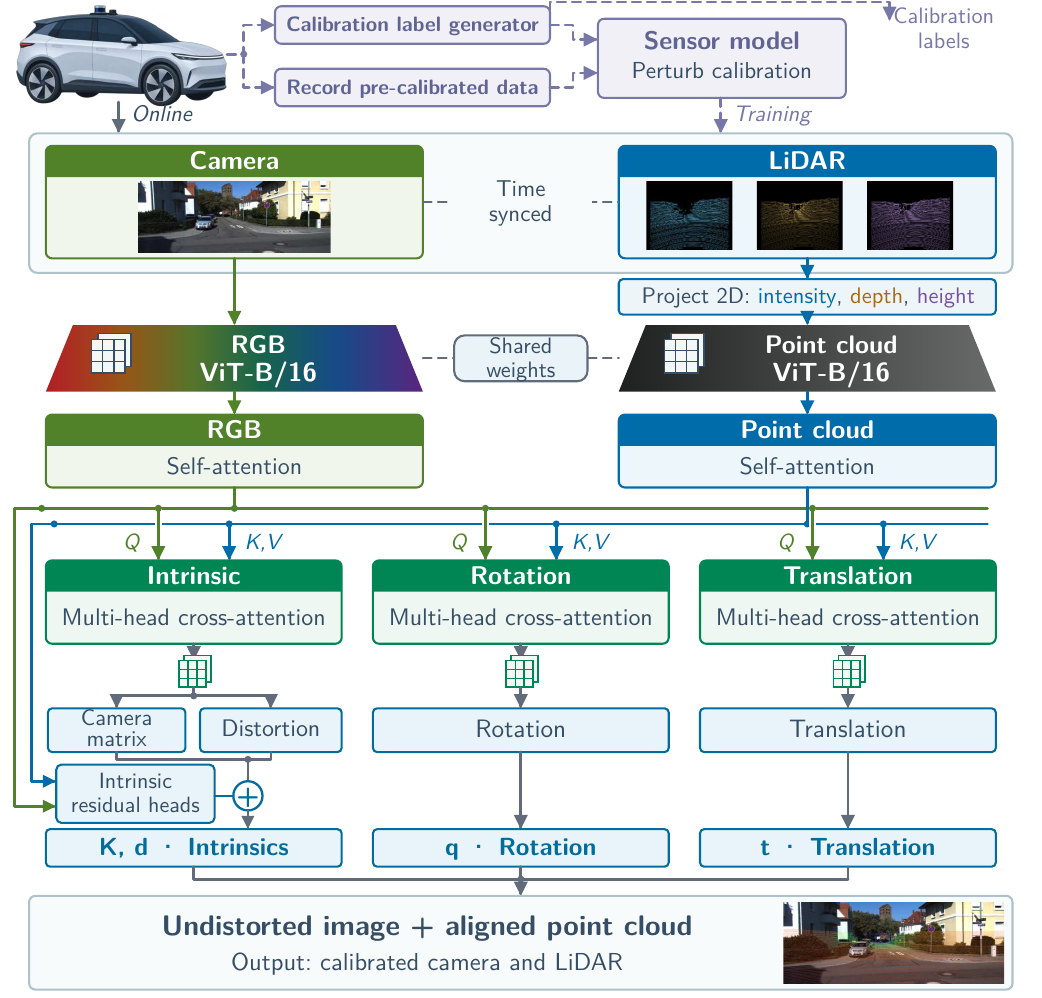}
\caption{Network Architecture of CaLiCaNet-T. The three cross-attention branches use the same \acs{ViT} features to learn separate camera--LiDAR correspondences for intrinsic calibration, rotation, and translation. Siamese \acs{ViT} feature extractors process the RGB image and the projected point cloud (intensity, depth, height) independently, after which three multi-head cross-attention modules with 16 heads each correlate the two modalities using the camera features as query and the LiDAR features as key--value.}
\label{fig:network_architecture}
\end{figure}

In this work, we consider LiDAR--camera calibration owing to the availability and 1-to-1 comparability of literature and datasets. However, the same formulation applies to a camera and a 3D ranging sensor (e.g., high-resolution radar) that provides a point cloud within their common field of view.

The LiDAR--camera self-calibration problem can be broadly formulated as a 3D--2D correspondence problem between the two modalities. For each 3D point, we distinguish between its projection onto the image plane and the corresponding point observed in the image. The projection is parameterized by the extrinsic and intrinsic parameters of the camera. The extrinsic parameters are the rotation and translation from the LiDAR frame to the camera frame, while the intrinsic parameters are the focal lengths, principal point, and distortion parameters of the camera lens. The calibration problem can then be formulated as finding the extrinsic and intrinsic parameters that minimize the reprojection error between the projected 3D points and the corresponding points observed in the image.

\setlength{\textfloatsep}{\beforeDomainSkip}
For a LiDAR point $\mathbf{p}_L \in \mathbb{R}^3$, its projection onto the rectified camera image is given in homogeneous coordinates by:
\begin{equation}
\lambda
\begin{bmatrix} u & v & 1 \end{bmatrix}^{\top}
=
K\left(R\mathbf{p}_L+\mathbf{t}\right),
\end{equation}
where $(u,v)$ is the image coordinate, $K$ is the camera intrinsic matrix, $R$ and $\mathbf{t}$ transform the point from the LiDAR frame to the camera frame, and $\lambda$ is the point depth in the camera frame.

Formally, we define self-calibration as the estimation of the intrinsic parameters of the camera and the extrinsic parameters between the camera and the 3D ranging sensor from measurements taken in a natural environment (targetless). The intrinsic parameters are defined as:
\begin{equation}
    \theta_{intr} = \{f_x, f_y, c_x, c_y, k_1, k_2, p_1, p_2\}
\end{equation}
where $f_x, f_y$ are the focal lengths, $c_x, c_y$ are the principal point coordinates, and $k_1, k_2, p_1, p_2$ are the radial and tangential distortion coefficients of the Brown--Conrady model\cite{Huai2024}. The extrinsic parameters are the unit quaternion $q = (q_w, q_x, q_y, q_z)$ representing the rotation $R$ and the translation vector $\mathbf{t} = (t_x, t_y, t_z)$.

Note that we explicitly chose Brown--Conrady's model to rectify lens distortion for the intrinsic camera calibration, while more advanced models such as the \ac{USM}\cite{Courbon2012} and Double Sphere\cite{Usenko2018} are available. We consider Brown--Conrady's model sufficient for the front cameras used in this work\cite{Huai2024,Lutz2026}, as the widest horizontal angle of view is approximately $90^\circ$ (KITTI, see \Cref{tab:dataset_comparison}). KITTI and Waymo provide the radial and tangential distortion coefficients, whereas nuScenes provides rectified images. Furthermore, we expect to project the LiDAR points more accurately by estimating $f_x$, $f_y$, $c_x$, and $c_y$ individually instead of assuming square pixels and a centered principal point.\looseness=-1\relax

\subsection{Generalizable Self-Calibration: Going beyond KITTI}
We consider domain shift as a mismatch between the distribution of the sensor measurements in the training dataset and that within the vehicle's \ac{ODD}. The distribution mismatch can be characterized by a variety of factors, such as different sensor resolutions, different sensor placements, and even different geographic environments. The domain shift problem due to differing environments is a well-visited topic (see \cite{Li2020}). Various public datasets are recorded in different geographical areas, like KITTI in Germany, nuScenes in Boston and Singapore, and Waymo in the US. For 3D object detection, Zheng et al.\cite{Zheng2023} observed a decrease in accuracy when training on one dataset and evaluating on another.\looseness=-1\relax

In the context of learning-based methods, the expected risk $R$ of a
model $f$ on a data distribution $\mathcal{D}$ is defined as:
\begin{equation}
    R(f) = \mathbb{E}_{(x,y) \sim \mathcal{D}} [L(f(x), y)]
\end{equation}
where $L$ is the loss function. Given $n$ samples from $\mathcal{D}$,
the empirical risk is defined as:
\begin{equation}\label{eq:empirical_risk}
    R_n(f) = \frac{1}{n}\sum_{i=1}^{n} L(f(x_i), y_i).
\end{equation}

Given a fixed model, independent samples, and a bounded loss function
$L \in [0,1]$, Hoeffding's inequality provides a bound on the probability
that the empirical risk deviates from the expected risk:
\begin{equation}
    \mathbb{P} \left( |R_n(f) - R(f)| > \epsilon \right)
    \leq 2 \exp \left( -2n\epsilon^2 \right)
\end{equation}
where $\epsilon$ is a positive number and $n$ is the number of samples. This bound illustrates how the risk estimate becomes more precise with more independent samples (e.g., from other datasets).

Consider two domains $\mathcal{D}_1$ and $\mathcal{D}_2$ with different
but related data distributions. When training separately, each network
learns features from its respective domain. By combining the domains, the model
can learn from a broader range of features. For equally weighted domains, the combined empirical risk is given by
\begin{equation}
    R_{\text{combined}}(f) = \tfrac{1}{2}\big[R_{n_1}^{(1)}(f) + R_{n_2}^{(2)}(f)\big],
\end{equation}
where $R_{n_d}^{(d)}(f)$ is the empirical risk in~\eqref{eq:empirical_risk} for $n_d$ samples from $\mathcal{D}_d$. We use this
basis and motivation to combine datasets from different domains and evaluate the
combined model on each dataset's validation split.

\subsection{Proposed Network Architecture: E2E Self-Calibration with Cross-Modality Attention}

In this work, we present CaLiCaNet-T (\textbf{Ca}mera \textbf{Li}DAR \textbf{Ca}libration \textbf{Net}work with \textbf{T}ransformers), a successor of CaLiCaNet\cite{Rachman2023CaLiCa}, to address the following gaps: (1) domain shift, by training on different domains with a \ac{ViT}, whose accuracy benefits more from additional training data compared to a \ac{CNN}~\cite{Dosovitskiy2021}, (2) lack of explainability, by supervising the cross-attention with camera--LiDAR correspondences and tracing each prediction back to individual camera and LiDAR patches, and (3) the larger residual yaw error compared to the other axes, by means of camera--LiDAR coherence. Similar to CaLiCaNet, we do not assume that the intrinsic camera calibration is correct. During vehicle operation, we estimate the miscalibration by comparing the intrinsic and extrinsic parameters predicted by the network with their end-of-line calibration values. 
Compared to its predecessor, CaLiCaNet-T uses a more comprehensive camera model by accounting for non-square pixels, an off-center principal point, and both radial and tangential lens distortion.

The network consists of a pair of Siamese feature extractors, three multi-modal cross-attention branches, and four query regressors, each with a feedforward network. The camera image and the projected LiDAR scan are processed by a shared ViT-B/16~\cite{Dosovitskiy2021} (see Section~I-A and Table~S1 in the supplementary material for architecture and training details). In our experiments, we project the LiDAR points using perturbed calibration parameters and encode height, depth, and intensity in the three channels. 

As shown in Fig.~\ref{fig:network_architecture}, we apply self-attention separately to the camera and LiDAR feature maps obtained from the ViT. We upgraded CaLiCaNet by replacing its correlation module with three cross-attention branches to learn the correspondence between the two modalities. Each prediction branch (intrinsic, rotation, translation) produces a distinct feature map. We compare the attribution maps to investigate whether each focuses its attention on different regions of the camera image. In \Cref{subsec:explainability}, we describe how we visualize the regions relevant to the estimation of each calibration parameter.

For each attention head, the cross-modal feature is calculated as:
\begin{equation}
\operatorname{Attention}(Q,K,V) = \operatorname{softmax}\left(\frac{QK^\top}{\sqrt{d_k}}\right)V,
\end{equation}
where the queries $Q$ are obtained from the camera features, the keys $K$ and values $V$ are obtained from the LiDAR features, and $d_k$ is the dimension of each attention head. We append a learned key--value pair and a zero key--value pair in each branch. The outputs of the attention heads are concatenated and projected to obtain the cross-attention output.

To account for camera features without a corresponding LiDAR feature, each prediction branch uses a learned null gate. From the camera feature and the cross-attention output, the gate predicts where a reliable correspondence is unlikely and reduces the contribution of cross-attention. Section~I-A of the supplementary material describes how the gate value is computed and applied.

Our approach lets the network learn which features are relevant for calibration, which is the main challenge in calibrating with unstructured targets. Therefore, we do not require the explicit detection of heuristically chosen calibration features, for example, pole-like objects as used in \cite{Nagy2019}. Unlike methods that rely on a semantic segmenter to discretize objects as calibration targets \cite{Liu2021,Luo2023a}, our attention-based approach operates at the patch level rather than the object level. By means of continuous attention weights, the network can select calibration features at a finer granularity for each patch without being constrained by predefined object categories or segmentation boundaries.

\subsubsection{Four-Frame Aggregation and Coherence Refinement}\label{subsubsec:coherence} 
\begin{figure}[!t]
    \centering
    \includegraphics[width=0.95\columnwidth]{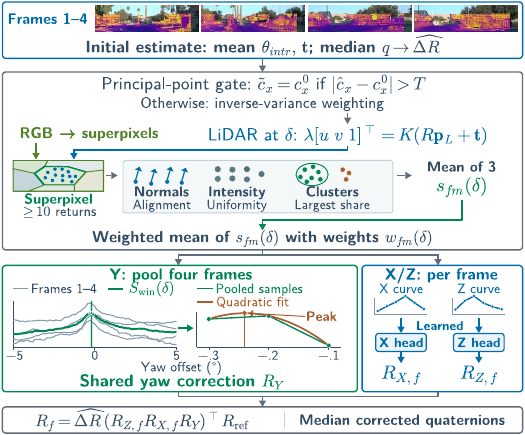}
    \caption{Four-frame aggregation and coherence refinement. Quadratic interpolation of the pooled coherence curve yields a shared yaw correction, while learned heads estimate the per-frame corrections about the camera $X$ and $Z$ axes. The corrected rotations are combined by means of the median quaternion.}
    \label{fig:waymo_yaw_coherence}
\end{figure}

We define a window as a set of four camera--LiDAR frame pairs from the same recording session. To obtain a single calibration estimate before coherence refinement, we average the four predictions for each intrinsic parameter and translation component. For rotation, the network predicts the quaternion representing $R\bar{R}^{\top}$, where $\bar{R}$ is the nominal rotation common to all three datasets. We align the quaternion signs with respect to the first frame, take the component-wise median, and normalize the result to unit length. \Cref{fig:waymo_yaw_coherence} illustrates the four-frame aggregation and coherence refinement.\par

A small yaw error shifts projected LiDAR returns laterally across superpixel boundaries, which motivates using the consistency of returns within each superpixel to refine yaw. We compute this consistency for different yaw offsets and use the peak of the resulting coherence curve to estimate the yaw correction. Note that an error in the horizontal coordinate of the principal point $c_x$ also results in a lateral shift of the projected LiDAR points. Consequently, the yaw refinement may partially compensate for an error in $c_x$. During inference, we use the end-of-line calibration value $c_x^0$ to refine the network estimate of $c_x$. To prevent outliers from shifting the peak of the yaw coherence curve, we discard the network estimate of $c_x$ and retain the end-of-line calibration value if the two differ by more than $T$ pixels. Otherwise, we combine both estimates by means of inverse-variance weighting.\par

Let $c_x$, $c_x^0$, and $\hat{c}_x$ denote the current value, the end-of-line calibration value, and the network estimate over four frames, respectively. The resulting $\tilde{c}_x$ is given by
\begin{equation}
\tilde{c}_x =
\begin{cases}
c_x^0, & |\hat{c}_x-c_x^0|>T,\\[4pt]
\displaystyle\frac{\sigma_n^2 c_x^0+\sigma_0^2\hat{c}_x}
{\sigma_n^2+\sigma_0^2}, & \text{otherwise},
\end{cases}
\end{equation}
where $T$ denotes the threshold, and $\sigma_0^2$ and $\sigma_n^2$ denote the assumed variance of the end-of-line calibration error and the mean squared error of $\hat{c}_x$ with respect to $c_x$, respectively. Since we assume a small drift in $c_x$, we attribute large discrepancies to errors in $\hat{c}_x$.

We vary the yaw offset around the initial window estimate from $-5^\circ$ to $5^\circ$ in steps of $0.1^\circ$. We segment each image into superpixels using the method of Felzenszwalb and Huttenlocher~\cite{Felzenszwalb2004}. At each trial offset $\delta$, we rotate each LiDAR scan about the camera $Y$ axis, reproject it, and group the points by image superpixel. Following Calib-Anything~\cite{Luo2023a}, we score each superpixel using the consistency of its LiDAR returns.
Here, $f=1,\ldots,4$ indexes the frames, $m$ indexes their superpixels, and $n_{fm}(\delta)$ counts the projected points after downsampling the LiDAR scan to one point per voxel of side length $0.1$~m. For each point $j$, let $\mathbf{n}_j$ denote its surface normal. We normalize the LiDAR intensity by the maximum intensity of the scan and denote its standard deviation within the superpixel by $\sigma_I$.
The coherence score of a nonempty superpixel is\looseness=-1\relax
\begin{equation}
s_{fm}(\delta)=\frac{1}{3}\left[\frac{\lambda_{\max}(A)}{\operatorname{tr}(A)}+\left(1-\frac{\sigma_I}{0.25}\right)_{+}+\frac{n_{\max}}{n_{fm}(\delta)}\right],
\end{equation}
where $A=\sum_j \mathbf{n}_j\mathbf{n}_j^\top$, $(\cdot)_+$ denotes the positive part, and $n_{\max}$ is the largest number of points in the superpixel belonging to a single DBSCAN cluster~\cite{Ester1996} (see Section~I-B of the supplementary material for the adaptive radius and point selection).
A small \ac{MLP} predicts the log-weight $\ell_{fm}$ from image and LiDAR statistics.
\begin{equation}
\begin{aligned}
S_{\mathrm{win}}(\delta)
&= \frac{\sum_{f,m} w_{fm}(\delta)s_{fm}(\delta)}
        {\sum_{f,m} w_{fm}(\delta)},\\
w_{fm}(\delta)
&= \mathbf{1}_{\{n_{fm}(\delta)\geq 10\}}
   \sqrt{n_{fm}(\delta)}\,\exp(\ell_{fm}).
\end{aligned}
\label{eq:coherence_score}
\end{equation}
We refine the peak of the pooled curve by quadratic interpolation and use its location as the yaw correction.

For the camera $X$ and $Z$ axes, we compute a separate coherence curve for each scan around the same initial window estimate. A~learned head for each axis predicts a correction from that scan's curve. For frame $f$, the corrected rotation is
\begin{equation}
R_f=\widehat{\Delta R}\,(R_{Z,f}R_{X,f}R_Y)^\top R_{\mathrm{ref}},
\end{equation}
where $\widehat{\Delta R}$ is the estimated rotation perturbation and $R_{\mathrm{ref}}$ the reference rotation. We combine the quaternions representing $R_f\bar{R}^{\top}$ as before. The translation and intrinsic estimates remain fixed during rotation refinement. We replace $\hat{c}_x$ with $\tilde{c}_x$ before computing the coherence curves and retain this value in the final calibration.

\subsubsection{Loss Functions}
The loss functions minimized by CaLiCaNet-T are given as:
\begin{equation}
\begin{aligned}
L_{\text{total}} &= \alpha L_{\text{intrinsic}} + \beta L_{\text{rotation}} + \gamma L_{\text{translation}} \\
&\quad + \lambda_{\text{aux}}L_{\text{auxiliary}} + \lambda_{\text{var}}L_{\text{variance}} + \lambda_{\text{reproj}}L_{\text{reprojection}} \\
&\quad + \lambda_{\text{att}}L_{\text{attention}} + \lambda_{\text{coh}}L_{\text{coherence}} + \lambda_{\text{win}}L_{\text{window}},
\end{aligned}
\end{equation}
where $\alpha=4.1$, $\beta=3$, and $\gamma=10$ are the weights for the intrinsic, rotation, and translation losses, respectively. We treat all loss weights as fixed hyperparameters except for $\lambda_{\text{att}}$, which we adapt during training.

$L_{\text{intrinsic}}$ supervises the prediction of camera intrinsic parameters, covering focal lengths, principal point, and distortion coefficients. $L_{\text{rotation}}$ combines the geodesic distance between the predicted and target rotations with a Huber penalty on the Euler-angle errors, weighted by $(3,5,0)$ for the camera $X$, $Y$, and $Z$ axes. Note that the geodesic term supervises all three axes. $L_{\text{translation}}$ supervises the predicted extrinsic translation and, for individual frames only, includes an additional Huber penalty on the normalized $t_x$ error. For the normalized intrinsic and translation parameters, we use parameter-weighted Huber losses.

In self-calibration, a network that only learns to correct miscalibration may over-correct even a well-calibrated input. We refer to the prevention of such over-correction as grounding. For cross-modal grounding, we feed a calibrated camera--LiDAR pair and a miscalibrated pair into the network in the same forward pass. The miscalibrated pair is supervised with the perturbed calibration parameters, while the auxiliary loss $L_{\text{auxiliary}}$ penalizes any predicted correction for the calibrated pair.

$L_{\text{variance}}$ penalizes insufficient prediction variance relative to the target variance, discouraging the network from predicting the mean of the target distribution. $L_{\text{reprojection}}$ applies a smooth-$L_1$ penalty to the pixel displacement of LiDAR points visible under both the reference and perturbed calibrations. We normalize the horizontal and vertical residuals by the corresponding reference focal lengths and set $\lambda_{\text{reproj}}=33$.

$L_{\text{attention}}$ supervises camera--LiDAR patch correspondences in all three branches and the null gate for camera patches without LiDAR support. For a camera patch with a valid LiDAR match, we use a Gaussian target centered at the projected correspondence, with a standard deviation of $0.7$ patches. The motivation is to explicitly train the network to learn cross-modal correspondences.

We apply the inverse correction in $R_f$. Since inversion negates the rotation vector, the reference corrections in degrees are $(\delta_X^\ast,\delta_Y^\ast,\delta_Z^\ast)^\top=-\operatorname{rotvec}(\widehat{\Delta R}^{\top}\Delta R)$, where $\Delta R$ is the applied perturbation. For $a\in\{X,Z\}$, $L_{\text{coherence}}$ penalizes $|\hat{\delta}_a-\delta_a^\ast|$ if $\delta_a^\ast$ lies within the sweep. For yaw, we train the superpixel weights with cross-entropy over the trial offsets. To compute $L_{\text{window}}$, we use four frame pairs with the same calibration perturbation and apply the same weighted intrinsic, rotation, and translation losses to the pooled estimate before coherence refinement (see Section~II-B of the supplementary material for window sampling and loss weights).

\subsubsection{Runtime Consideration}
We assume that the calibration drifts slowly during vehicle operation. Therefore, we design CaLiCaNet-T for online, but not real-time calibration, with one estimate per four-frame window. Under our setup, this takes $1.25\pm0.47$~s per window ($n=600$, see runtime breakdown in supplementary Section~IV-C).

\begin{table*}[!t]
\centering
\small
\caption{End-to-end calibration accuracy in the combined, dataset-specific, zero-shot, and fine-tuned settings.}
\label{tab:calib_accuracy}
\setlength{\tabcolsep}{1.05pt}
\renewcommand{\arraystretch}{.92}
\setlength{\aboverulesep}{1.1pt}\setlength{\belowrulesep}{1.1pt}
\begin{tabular*}{\textwidth}{@{\extracolsep{\fill}}ll*{16}{r}@{}}
\toprule
\multicolumn{18}{@{}l}{\rlap{\hbox to\textwidth{Held-out validation MAE, network $K$\hfil(see Section~IV-A of the supplementary material for confidence intervals)}}} \\
Dataset & Training strategy & \multicolumn{3}{c}{Euler angles [$^\circ$]} & \multicolumn{4}{c}{Translation [cm]} & \multicolumn{4}{c}{Intrinsics [\% nominal]} & \multicolumn{4}{c}{Distortion [$10^{-3}$]} & Reproj. \\
\cmidrule(lr){3-5}\cmidrule(lr){6-9}\cmidrule(lr){10-13}\cmidrule(lr){14-17}\cmidrule(l){18-18}
(windows) & (epoch) & $r_x$ & $r_y$ & $r_z$ & $t_x$ & $t_y$ & $t_z$ & Mean & $f_x$ & $f_y$ & $\hat c_x$ & $c_y$ & $k_1$ & $k_2$ & $p_1$ & $p_2$ & {[px]} \\
\midrule
KITTI    & Combined (43)          & \textbf{0.111} & \textbf{0.133} & \textbf{0.049} & \textbf{1.03} & \textbf{0.48} & \textbf{1.13} & \textbf{0.88} & \textbf{0.279} & \textbf{0.318} & \textbf{0.264} & \textbf{1.071} & \textbf{5.007} & \textbf{7.984} & \textbf{0.611} & \textbf{0.865} & \textbf{6.75} \\
(1,100)  & Dataset-specific (78) & 0.171 & 0.195 & 0.085 & 1.48 & 0.83 & 1.53 & 1.28 & 0.357 & 0.393 & 0.406 & 1.577 & 7.679 & 10.743 & 0.830 & 1.111 & 10.31 \\
\addlinespace[2pt]
nuScenes & Combined (43)          & \textbf{0.142} & \textbf{0.190} & \textbf{0.059} & \textbf{0.58} & \textbf{0.55} & \textbf{1.09} & \textbf{0.74} & 0.138 & 0.269 & \textbf{0.248} & 0.654 & 1.519 & 3.684 & 0.178 & 0.190 & \textbf{9.84} \\
(1,485)  & Dataset-specific (118) & 0.157 & 0.193 & 0.073 & 0.62 & 0.70 & 1.22 & 0.85 & \textbf{0.137} & \textbf{0.168} & 0.261 & \textbf{0.645} & \textbf{1.306} & \textbf{3.235} & \textbf{0.165} & \textbf{0.182} & 10.47 \\
\addlinespace[2pt]
Waymo    & Combined (43)          & 0.195 & \textbf{0.247} & \textbf{0.107} & \textbf{1.65} & \textbf{0.96} & \textbf{1.11} & \textbf{1.24} & \textbf{0.324} & 0.478 & \textbf{0.896} & 1.098 & \textbf{3.534} & \textbf{12.546} & \textbf{0.365} & \textbf{0.327} & \textbf{24.25} \\
(9,884)  & Dataset-specific (20) & \textbf{0.173} & 0.272 & 0.168 & 1.96 & 1.24 & 1.39 & 1.53 & 0.384 & \textbf{0.469} & 0.939 & \textbf{1.084} & 5.398 & 20.018 & 0.578 & 0.459 & 25.23 \\
\midrule
All & Combined (43)      & 0.181 & 0.230 & 0.096 & 1.47 & 0.87 & 1.11 & 1.15 & 0.298 & 0.439 & 0.763 & 1.042 & 3.424 & 11.088 & 0.364 & 0.358 & 20.99 \\
\noalign{\vbox to 0pt{\kern.90pt\hbox{\kern-3bp\color[rgb]{.212,.306,.396}%
  \vbox{\hrule height .88bp
    \hbox to \dimexpr\textwidth+6bp\relax{\vrule width .88bp height 29.31bp\hfil\vrule width .88bp height 29.31bp}%
    \hrule height .88bp}}\vss}}
\midrule
\multicolumn{18}{@{}l}{\textit{Unseen dataset}} \\
PandaSet & Zero-shot (---) & 0.615 & 1.515 & 0.526 & 12.00 & 33.13 & 20.25 & 21.79 & 5.707 & 8.295 & 5.538 & 8.749 & 10.881 & 115.708 & 1.247 & 1.397 & 131.74 \\
(716) & Fine-tuned (9) & 0.088 & 0.110 & 0.066 & 1.64 & 0.82 & 2.02 & 1.49 & 0.179 & 0.328 & 0.375 & 0.575 & 2.669 & 7.968 & 0.291 & 0.322 & 10.53 \\
\midrule
\end{tabular*}\par\nointerlineskip
\begin{tabular*}{\textwidth}{@{}p{.54\textwidth}@{\extracolsep{\fill}}l@{}}
Rotation axis mean\quad Combined (43) $0.169^\circ$\quad Dataset-specific $0.192^\circ$ & \\
\midrule
Combined (43), 11,949 windows, $c_x^0-c_x=\pm 5$~px & $f_x,f_y,\tilde{c}_x,c_y$ [\% nominal]\qquad 0.297, 0.439, 0.438, 1.043 \\
\bottomrule
\end{tabular*}
\end{table*}

\subsection{Explainability}
\label{subsec:explainability}

To visualize the regions relevant to each prediction, we adapt the transformer attribution method proposed by Chefer et al.\cite{Chefer2021MM}. We adapt the fusion attribution to account for the camera--LiDAR feature interaction and generate separate relevance maps for the image and projected LiDAR input.

To obtain a separate relevance map for each calibration parameter $j$, we backpropagate the gradient of a single scalar, $|\hat{\theta}_j|$. For intrinsics and translation, we subtract the reference value from the per-frame prediction to obtain $\hat{\theta}_j$ in normalized units and meters, respectively. For rotation, we use the skew-symmetric part of the relative rotation $D=\hat{R}R_{\mathrm{ref}}^\top$, i.e., $S=\tfrac12(D-D^\top),\qquad (\hat{\theta}_x,\hat{\theta}_y,\hat{\theta}_z)=(S_{32},S_{13},S_{21})$.

\begin{samepage}Let $F^m_{ic}$ denote the feature at patch $i$ and channel $c$ for modality $m$, where $m$ is camera or LiDAR. The initial relevance of each patch at the fusion input is calculated as:
\begin{equation}
s_i^m = \sum_c \max\left(0, F^m_{ic}\frac{\partial |\hat{\theta}_j|}{\partial F^m_{ic}}\right).
\end{equation}\end{samepage}%
The method combines attention with gradients and propagates relevance through the attention layers. The relevance score for input patch $i$ is then:
\begin{equation}
r_i^m = \sum_k s_k^m R^m_{ki},
\end{equation}
where $R^m_{ki}$ relates the relevance at fusion patch $k$ to input patch $i$ (see Section~III-B of the supplementary material for the relevance propagation). The maps are normalized separately for each modality and predicted parameter. Fig.~\ref{fig:dataset_correspondence}(b) shows per-frame relevance before aggregation and refinement. In 74\% of the comparisons over 576 additional frames, masking the 5\% most relevant patches changed the prediction more than masking the same number of randomly selected patches (see Section~III-D of the supplementary material for the masking procedure). The exception is translation when masking camera patches on nuScenes and Waymo. This can be explained by the fact that the translation estimate depends mainly on the LiDAR input, which provides the depth that the RGB image lacks.

\subsection{Combined Dataset: KITTI, Waymo, and nuScenes}

To implement cross-domain training (see \Cref{tab:dataset_comparison}), we combined KITTI, Waymo, and nuScenes and mapped the intrinsic and extrinsic calibration parameters to each individual frame. The resulting dataset is a large-scale (228,817 training and 50,545 validation frames) cross-domain dataset specifically tailored for the camera--LiDAR sensor calibration learning task. As in LCCNet\cite{Lv2021}, we hold out KITTI odometry sequence 00 for validation. For training, we use the remaining available raw drives. For Waymo and nuScenes, we use the official training and validation splits.

To address the dataset imbalance caused by Waymo's significantly larger number of frames relative to KITTI and nuScenes, equal-weighted sampling is applied during training. Each dataset has an equal probability of being sampled, with replacement. For the end-to-end experiments, we perturb both the intrinsic and extrinsic parameters. For the extrinsic-only experiments, we perturb only the extrinsic parameters and keep the intrinsic parameters fixed throughout calibration (see Section~II-A of the supplementary material for details on frame selection and perturbation ranges).

\normalsize
\baselineskip=11.6pt
\section[Evaluation]{Evaluation\protect\footnotemark}
\footnotetext{To facilitate reproducibility and encourage direct comparisons in future work, we make the dataset generation and evaluation source code of CaLiCaNet-T publicly available at \url{https://github.com/aryasenna/CaLiCaNet-T} and the network weights at \url{https://huggingface.co/aryasenna/CaLiCaNet-T}.}

\begin{table*}[!t]
\caption{Comparison of extrinsic-only calibration accuracy with state-of-the-art methods on KITTI and nuScenes.}
\label{tab:sota_knownK}
\setlength{\aboverulesep}{1.1pt}\setlength{\belowrulesep}{1.1pt}
\centering
\small
\renewcommand{\arraystretch}{.92}
\setlength{\tabcolsep}{1.85pt}
\begin{tabular*}{\textwidth}{@{\extracolsep{\fill}}lcc*{9}{c}@{}}
\toprule
& Training / & Evaluation & \multicolumn{4}{c}{Euler angles [\si{\degree}]} & \multicolumn{4}{c}{Translation MAE [cm]} & Reproj. \\
\cmidrule(lr){4-7}\cmidrule(lr){8-11}\cmidrule(l){12-12}
Method & search range & range & $r_x$ & $r_y$ & $r_z$ & Mean & $t_x$ & $t_y$ & $t_z$ & Mean & {[px]} \\ \midrule
\multicolumn{12}{@{}l}{\textit{KITTI, LCCNet protocol}} \\
LCCNet (1 stage)\cite{Lv2021} & $\pm20^\circ$, $\pm1.5$~m\textsuperscript{a} & $\pm5^\circ$, $\pm0.25$~m & 0.137 & 0.623 & 0.292 & 0.351 & 7.21 & 2.66 & 3.70 & 4.52 & 15.96 \\
LCCNet (5 stages)\cite{Lv2021} & $\pm20^\circ$, $\pm1.5$~m\textsuperscript{a} & $\pm5^\circ$, $\pm0.25$~m & \textbf{0.018} & 0.162 & 0.048 & 0.076 & \textbf{0.19} & \textbf{0.49} & 1.21 & \textbf{0.63} & 3.38 \\
CMRNext\cite{Cattaneo2025CMRNext} & $\pm20^\circ$, $\pm1.5$~m\textsuperscript{a} & $\pm5^\circ$, $\pm0.25$~m & 0.039 & \textbf{0.053} & 0.083 & \textbf{0.058} & 1.71 & 0.95 & 2.78 & 1.81 & 2.35 \\
Calib-Anything\cite{Luo2023a} & $\pm5^\circ$, $\pm0.25$~m\textsuperscript{b} & $\pm5^\circ$, $\pm0.25$~m & 0.178 & 0.141 & 0.170 & 0.163 & 5.49 & 3.12 & 6.24 & 4.95 & 5.85 \\
Ours, extrinsic-only & $\pm5^\circ$, $\pm0.25$~m & $\pm5^\circ$, $\pm0.25$~m & 0.078 & 0.056 & \textbf{0.048} & 0.061 & 0.92 & 0.51 & \textbf{1.15} & 0.86 & \textbf{2.09} \\ \midrule
DST-Calib\cite{Huang2026DSTCalib} & $\pm3^\circ$, $\pm0.3$~m\textsuperscript{c} & $\pm3^\circ$, $\pm0.3$~m\textsuperscript{c} & 0.136 & 0.247 & 0.320 & 0.234 & 5.92 & 2.54 & 4.66 & 4.37 & 5.94 \\
Ours, extrinsic-only & $\pm5^\circ$, $\pm0.25$~m & $\pm3^\circ$, $\pm0.3$~m\textsuperscript{c} & \textbf{0.075} & \textbf{0.055} & \textbf{0.049} & \textbf{0.060} & \textbf{0.98} & \textbf{0.46} & \textbf{1.06} & \textbf{0.83} & \textbf{2.11} \\ \midrule
\multicolumn{12}{@{}l}{\textit{KITTI, BEVCalib protocol}} \\
BEVCalib\cite{Yuan2025} & $\pm20^\circ$, $\pm1.5$~m & $\pm5^\circ$, $\pm0.25$~m & 0.047 & \textbf{0.028} & \textbf{0.015} & \textbf{0.030} & \textbf{0.25} & 0.85 & 1.39 & 0.83 & 1.36 \\
Ours, extrinsic-only & $\pm5^\circ$, $\pm0.25$~m & $\pm5^\circ$, $\pm0.25$~m & \textbf{0.024} & 0.039 & 0.042 & 0.035 & 0.92 & \textbf{0.39} & \textbf{0.93} & \textbf{0.75} & \textbf{0.87} \\ \midrule
\multicolumn{12}{@{}l}{\textit{nuScenes, official validation split}} \\
BEVCalib\cite{Yuan2025} & $\pm20^\circ$, $\pm1.5$~m & $\pm5^\circ$, $\pm0.25$~m & 0.195 & 0.123 & 0.157 & 0.158 & 1.22 & 5.84 & 2.01 & 3.02 & 13.45 \\
Ours, extrinsic-only & $\pm5^\circ$, $\pm0.25$~m & $\pm5^\circ$, $\pm0.25$~m & \textbf{0.040} & \textbf{0.118} & \textbf{0.048} & \textbf{0.069} & \textbf{0.43} & \textbf{0.43} & \textbf{0.86} & \textbf{0.58} & \textbf{3.70} \\
\bottomrule
\end{tabular*}\par
\smallskip
\footnotesize\noindent\makebox[\textwidth][l]{\textsuperscript{a}First stage.\qquad
\textsuperscript{b}Search range.\qquad
\textsuperscript{c}$\pm1^\circ$ about $x$ and $y$, $\pm3^\circ$ about $z$, $\pm0.3$~m along $x$, $\pm0.1$~m along $y$ and $z$.}
\end{table*}

\begin{figure*}[!t]
    \centering
    \begin{minipage}[t]{0.601\textwidth}
        \vspace{0pt}
        \centering
        \includegraphics[width=\linewidth]{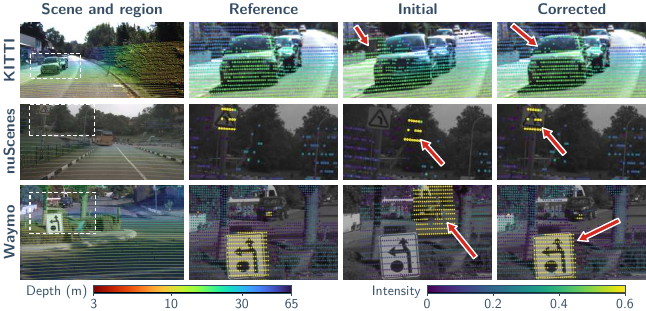}
        \caption{Qualitative extrinsic correction on KITTI, nuScenes, and Waymo. Each row compares the reference, initial miscalibration, and predicted four-frame correction, using the reference camera intrinsics. Points are colored by depth (nuScenes and Waymo crops: intensity).}
        \label{fig:qualitative_correction}
    \end{minipage}\hfill
    \begin{minipage}[t]{0.376\textwidth}
        \vspace{0pt}
        \centering
        \includegraphics[width=\linewidth]{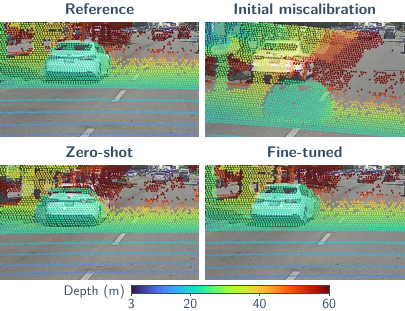}
        \caption{Qualitative comparison of zero-shot and fine-tuned calibration on the same PandaSet validation frame. Points are colored by depth.}
        \label{fig:pandaset_transfer}
    \end{minipage}
\end{figure*}

\subsection{Calibration Accuracy}

We report the \ac{MAE} of each intrinsic parameter. Since the focal lengths and image resolutions differ between the datasets, errors in pixels are not directly comparable. Therefore, for $f_x$, $f_y$, $c_x$, and $c_y$, the error is expressed as a percentage of the nominal dataset value. For the distortion coefficients $k_1$, $k_2$, $p_1$, and $p_2$, the error is reported in coefficient units, since their nominal values can be zero (e.g., on nuScenes).\looseness=-1\relax

For extrinsic calibration, we decompose both the predicted and target rotations as $R\bar{R}^{\top}=R_z(r_z)R_y(r_y)R_x(r_x)$ and report the MAE of each Euler angle and the average of the three MAEs, both in degrees. Translation is evaluated using the MAE of each coordinate and the average of the three MAEs, reported in centimeters.\looseness=-1\relax

The reprojection error quantifies the residual camera--LiDAR misalignment in pixels (see Fig.~\ref{fig:front_image}). We reproject each LiDAR point onto the undistorted image using the reference and predicted calibrations. Over $F$ frames with at least one valid point, the reprojection error is $e=\sum_f\left(\sum_{i\in V_f}\|(\hat u_{fi},\hat v_{fi})-(u_{fi},v_{fi})\|_2/|V_f|\right)/F$, where $V_f$ contains the points in frame $f$ with positive depth under both calibrations and at least one projection within the image. \Cref{tab:calib_accuracy} compares the end-to-end calibration accuracy of the combined and dataset-specific networks on KITTI, nuScenes, and Waymo. For the dataset-specific networks, we select the checkpoints closest to 3.36 million training samples per dataset, the expected count for combined training. We report the rotation errors after coherence refinement. We evaluate 12,469 four-frame windows in total, with 1,100 from KITTI, 1,485 from nuScenes, and 9,884 from Waymo. We apply the same calibration perturbation to all four frame pairs in each window.\looseness=-1\relax

Compared to the dataset-specific networks, the combined network reduces the mean rotation and translation errors by 35.0\% and 31.1\% on KITTI, by 7.6\% and 12.8\% on nuScenes, and by 10.5\% and 18.9\% on Waymo. Across all validation windows, the combined network also reduces the average MAE of the focal lengths and the principal point from 0.67\% to 0.64\%, and the MAEs of the distortion coefficients by 26\% to 36\%. Only the MAE of $f_y$ is higher, mainly due to nuScenes (see \Cref{tab:calib_accuracy}). Trained to the end of their schedules, the dataset-specific networks achieve average rotation and translation MAEs of $0.164^\circ$ and 1.09~cm, compared to $0.169^\circ$ and 1.15~cm for the combined network. Therefore, a single network is comparable to three fully trained networks, with 10.1 instead of 13.7 million training samples in total.

For the extrinsic-only comparison in \Cref{tab:sota_knownK}, we follow the LCCNet and BEVCalib protocols on KITTI and use the official nuScenes validation split (see Table~S4 in the supplementary material for frame counts and per-axis perturbation limits). Within each comparison, the methods use the same frame IDs and synthetic perturbations. To compare our approach objectively with the state of the art, we follow the dataset split and perturbation range defined in the respective papers for evaluation. We also use the pretrained networks as published by their authors.

Under the LCCNet protocol, the rotation MAEs averaged over the three axes are $0.351^\circ$ after one LCCNet stage, $0.076^\circ$ after five stages, and $0.061^\circ$ for our extrinsic-only model. CMRNext achieves $0.058^\circ$ using the released three-stage weights with OpenCV solvePnPRansac, while LCCNet after five stages gives the lowest translation MAE (0.63~cm). Compared to BEVCalib on its KITTI validation split, we obtain a lower average translation MAE and a lower reprojection error, but a higher average rotation MAE. On nuScenes, our extrinsic-only model obtains $0.069^\circ$ compared with $0.158^\circ$ for BEVCalib.

\Cref{fig:qualitative_correction} shows how the predicted extrinsic correction changes the LiDAR projection in one validation scene from each dataset. We use the extrinsic-only networks trained separately on KITTI and nuScenes and the end-to-end network trained on Waymo.

\subsection{Zero-Shot Evaluation and Fine-Tuning}

To investigate how well the network generalizes to an unseen sensor setup and environment, we use the combined network at epoch 43 for zero-shot evaluation on 716 PandaSet validation windows. Without any training on PandaSet, we reduce the rotation MAE by more than 40\% in each of the 103 scenes. Over all 716 windows, the average rotation MAE decreases by 64.2\%, from $2.472^\circ$ to $0.886^\circ$. However, the average translation MAE increases from 12.57 to 21.79~cm, mainly due to a bias of $-33.12$~cm in $t_y$. Within each training dataset, the translation between camera and LiDAR varies by only a few centimeters. Therefore, the network can memorize these sensor positions, which limits the generalization of the translation estimate to unseen sensor setups.

We then fine-tune the network on earlier frames of the same scenes for ten epochs (2~h~20~min excluding validation). For the same validation windows and perturbations, the average rotation and translation MAEs decrease to $0.088^\circ$ and 1.49~cm, respectively (see \Cref{tab:calib_accuracy} and Section~IV-A of the supplementary material for the PandaSet split and window selection). This shows that the combined network can be adapted to an unseen sensor setup, with an accuracy comparable to that on the training datasets. An example is shown in \Cref{fig:pandaset_transfer}.

\subsection{Camera--LiDAR Correspondence and Attribution}

\begin{figure*}[!t]
  \centering
  \includegraphics[width=\textwidth]{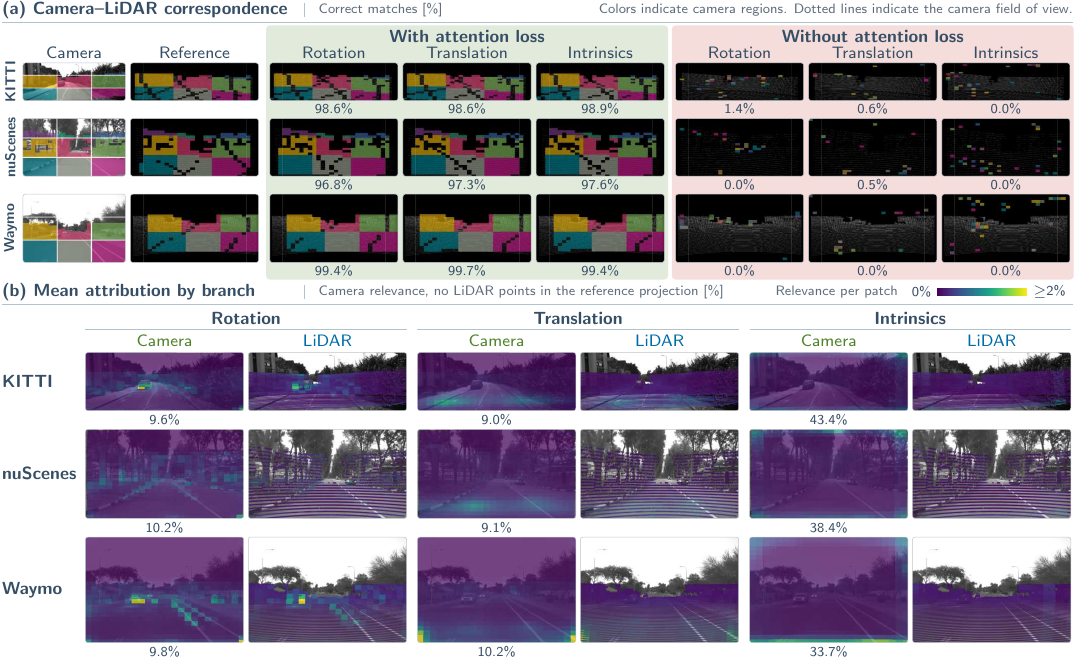}
  \caption{Camera--LiDAR correspondences (a) and attribution maps (b) of the combined network for one validation frame each from KITTI, nuScenes, and Waymo. In (a), we show the attention-weighted mean position in a $5\times5$ neighborhood of the LiDAR patch receiving the highest attention. We report the percentage of camera patches with a valid projection whose best LiDAR match exceeds the null weight and is centered within one patch spacing of the projection (see Section~III-A of the supplementary material for projection details and validity criteria). Without the attention loss, we show a network trained on 10\% of the training frames (see Section~IV-D). Attribution maps are available for each predicted parameter, but for brevity, we show only the mean for each branch in (b), superimposed on the reference image. The network receives the image with perturbed intrinsics. We show LiDAR relevance only at the projected points.}
  \label{fig:dataset_correspondence}
\end{figure*}

We use two validation windows (eight frames) from each of the three datasets for attribution analysis. In \Cref{fig:dataset_correspondence}, we show the first frame of the second window from each dataset. For each example in \Cref{fig:dataset_correspondence}(a), the combined network obtains similar camera--LiDAR correspondences for all three branches. For the eight frames per dataset used for attribution analysis, the three branches correctly match on average 96\% of the camera patches with a valid projection on KITTI and nuScenes, compared to 83\% on Waymo. Section~III-C and Table~S2 in the supplementary material give the correspondence percentages and relevance shares for each branch and dataset. In all 24 frames, patches without LiDAR points in the reference projection account for a larger share of the camera relevance for intrinsic calibration than for rotation and translation. This observation is consistent with the fact that extrinsic calibration relies on camera--LiDAR correspondences, whereas intrinsic calibration can also exploit image features alone (e.g., the apparent curvature of straight lines due to lens distortion).

\subsection{Ablation Studies}

To isolate the effect of coherence refinement, we use the combined network and the same 12,469 four-frame validation windows as in \Cref{tab:calib_accuracy}. \Cref{tab:coherence_ablation} shows a reduction in the MAE of all three Euler angles on each dataset, except for $r_x$ on nuScenes. The largest reduction is in $r_y$ on Waymo, from $0.3249^\circ$ to $0.2459^\circ$. Furthermore, using four frames instead of one reduces the average rotation and translation MAEs by 27\%. To isolate the effect of the auxiliary loss, we train the network with and without this loss on 10\% of the training frames. Without the auxiliary loss, the average rotation MAE for a calibrated input increases from $0.078^\circ$ to $0.218^\circ$ over 2,494 windows. To isolate the effect of the attention loss, we repeat this training without it and evaluate the camera--LiDAR correspondences as in \Cref{fig:dataset_correspondence}(a). On the 24 frames used for attribution analysis, the average percentage of correctly matched camera patches decreases from 80\% to less than 1\% (see \Cref{tab:coherence_ablation}, and Section~IV-B of the supplementary material for experimental details and further results).

To isolate the effect of the end-of-line calibration on yaw refinement, we perturb $f_x$, $f_y$, $c_x$, and $c_y$ within $\pm10\%$ of their nominal values and use the same network estimates in both experiments. We first compute the coherence curve using the network estimate of $c_x$ directly. We then incorporate the end-of-line calibration value of $c_x$ as a prior through thresholding and inverse-variance weighting. For this ablation, we obtain $c_x^0$ by adding an offset $\Delta c_x=\pm5$~px to the dataset value $c_x$. The simulated drift is therefore $c_x-c_x^0=-\Delta c_x$. We select every 24th validation window from each dataset, yielding a total of 520 windows to determine $T$ and $\sigma_n$. In both experiments, we evaluate the combined network on all remaining 11,949 windows. Thresholding and inverse-variance weighting reduce the yaw MAE from $0.2453^\circ$ to $0.1606^\circ$ on Waymo. On KITTI and nuScenes, the changes are $-0.003^\circ$ (95\% CI $[-0.008^\circ,+0.001^\circ]$) and $-0.005^\circ$ (95\% CI $[-0.015^\circ,+0.003^\circ]$), respectively (see Section~IV-B of the supplementary material for the bootstrap procedure).

\begin{table}[!t]
    \caption{Rotation MAE and correct matches in the ablation studies.}
    \label{tab:coherence_ablation}
\setlength{\aboverulesep}{2.0pt}\setlength{\belowrulesep}{2.0pt}
    \centering
    \footnotesize
    \setlength{\tabcolsep}{2pt}
    \begin{tabular*}{\columnwidth}{@{\extracolsep{\fill}}lrrrrrr@{}}
        \toprule
        & \multicolumn{2}{c}{$r_x$ [\si{\degree}]} & \multicolumn{2}{c}{$r_y$ [\si{\degree}]} & \multicolumn{2}{c@{}}{$r_z$ [\si{\degree}]} \\
        \cmidrule(lr){2-3}\cmidrule(lr){4-5}\cmidrule(l){6-7}
        \multicolumn{7}{@{}l}{Coherence refinement, 12,469 windows, $\hat{c}_x$} \\
        Dataset & Off & On & Off & On & Off & On \\
        \midrule
        KITTI    & 0.1118 & \textbf{0.1102} & 0.1496 & \textbf{0.1326} & 0.0492 & \textbf{0.0485} \\
        nuScenes & \textbf{0.1407} & 0.1421 & 0.2108 & \textbf{0.1904} & 0.0591 & \textbf{0.0585} \\
        Waymo    & 0.1998 & \textbf{0.1950} & 0.3249 & \textbf{0.2459} & 0.1098 & \textbf{0.1072} \\
        \hspace{0.5em}$\hookrightarrow$ Seen rigs   & 0.1978 & \textbf{0.1931} & 0.3204 & \textbf{0.2465} & 0.1089 & \textbf{0.1063} \\
        \hspace{0.5em}$\hookrightarrow$ Unseen rigs & 0.2639 & \textbf{0.2573} & 0.4722 & \textbf{0.2280} & 0.1408 & \textbf{0.1388} \\
        \midrule
        \multicolumn{7}{@{}l}{Coherence on, 11,949 windows, $c_x^0-c_x=\pm5$~px} \\
        Dataset & $\hat{c}_x$ & $\tilde{c}_x$ & $\hat{c}_x$ & $\tilde{c}_x$ & $\hat{c}_x$ & $\tilde{c}_x$ \\
        \midrule
        KITTI & 0.1102 & \textbf{0.1100} & 0.1336 & \textbf{0.1301} & 0.0486 & \textbf{0.0484} \\
        nuScenes & \textbf{0.1420} & 0.1421 & 0.1899 & \textbf{0.1847} & \textbf{0.0583} & 0.0584 \\
        Waymo & \textbf{0.1955} & 0.1956 & 0.2453 & \textbf{0.1606} & 0.1072 & \textbf{0.1071} \\
        \hspace{0.5em}$\hookrightarrow$ Seen rigs & \textbf{0.1935} & 0.1937 & 0.2459 & \textbf{0.1584} & 0.1063 & \textbf{0.1061} \\
        \hspace{0.5em}$\hookrightarrow$ Unseen rigs & \textbf{0.2593} & 0.2594 & \textbf{0.2276} & 0.2343 & 0.1381 & \textbf{0.1377} \\
        All & \textbf{0.1816} & 0.1817 & 0.2289 & \textbf{0.1608} & 0.0962 & \textbf{0.0961} \\
        \midrule
        \multicolumn{7}{@{}l}{Loss functions, 10\% of the training frames} \\
        & \multicolumn{2}{c}{KITTI} & \multicolumn{2}{c}{nuScenes} & \multicolumn{2}{c@{}}{Waymo} \\
        Loss & Off & On & Off & On & Off & On \\
        \midrule
        Auxiliary [\si{\degree}] & 0.1649 & \textbf{0.0544} & 0.2227 & \textbf{0.0743} & 0.2230 & \textbf{0.0815} \\
        Attention [\%] & 0.4 & \textbf{84.7} & 0.3 & \textbf{83.0} & 0.2 & \textbf{71.1} \\
        \bottomrule
    \end{tabular*}
\end{table}

We further investigate the generalization capability of CaLiCaNet-T across sensor rigs seen and unseen during training, based on their LiDAR beam elevation angles. Only the Waymo fleet allows this comparison, since the KITTI and nuScenes vehicles are already represented in the training data. Out of 202 Waymo validation segments, 196 (9,590 windows) have beam elevation angles present in the training dataset, while the remaining six (294 windows) correspond to five unseen patterns.

For the unseen sensor rigs, coherence refinement reduces the yaw MAE of the combined network from $0.4722^\circ$ to $0.2280^\circ$, compared to a reduction from $0.3204^\circ$ to $0.2465^\circ$ for the previously seen sensor rigs. Coherence refinement reduces the yaw MAE in five of the six segments recorded with unseen sensor rigs. Overall, the difference in yaw MAE between the two groups decreases from $0.152^\circ$ to $0.019^\circ$. However, this observation is limited by the small number of unseen sensor rigs, the variation in yaw MAE across the six segments, and the differences in scene content between the two groups.

\section{Conclusion}

This work presents CaLiCaNet-T, a transformer-based end-to-end camera--LiDAR self-calibration network trained on a cross-domain dataset. We demonstrate that the network achieves accurate calibration across different sensor setups and geographic areas and reduces the rotation error in a zero-shot setting. Furthermore, our attribution method lets us visualize which camera and LiDAR features contribute to each calibration prediction. Our key contributions include (1) an end-to-end network that uses supervised cross-modal attention to estimate intrinsic parameters (including radial and tangential distortion) and extrinsic parameters without assuming square pixels or a centered principal point, (2) a novel parameter-specific attribution method that uses the gradients at the fusion inputs to visualize which camera and LiDAR patches contribute to each calibration prediction, (3) refinement of the estimated rotation by exploiting camera--LiDAR coherence across four frames, and (4) publicly available source code, trained weights, and evaluation pipeline, including the generation of a large-scale cross-domain dataset combining KITTI, Waymo, and nuScenes.\looseness=-1\relax

\begingroup\parskip=0pt minus 0.1ex\relax
On the combined validation set, a single network trained on KITTI, Waymo, and nuScenes achieves lower average MAEs for rotation, translation, focal lengths, and principal point than the dataset-specific networks trained on the same number of samples per dataset. It also reduces the MAEs of the distortion coefficients by 26\% to 36\%. Its rotation and translation accuracy is comparable to that of three fully trained dataset-specific networks. On PandaSet, the average rotation MAE decreases from $2.472^\circ$ to $0.886^\circ$ without any training on this dataset. Ten epochs of fine-tuning adapt the network to the new sensor setup and reduce the average rotation and translation MAEs to $0.088^\circ$ and 1.49~cm.

In future work, we plan to put the explainable design of CaLiCaNet-T into use by investigating whether changes in the attribution maps in low light or bad weather (e.g., rain) coincide with larger calibration errors. We will also consider new datasets with different sensor setups and decalibration measured in the field.\looseness=-1\relax
\par\endgroup

\begingroup\hypersetup{urlcolor=black}\tolerance=1300\hyphenpenalty=35\doublehyphendemerits=8000\interlinepenalty=100

\renewcommand{\IEEEbibitemsep}{0.5pt minus 0.5pt}\IEEEtriggercmd{\setlength{\itemsep}{0.35pt}}\IEEEtriggeratref{9}
\def\BIBdecl{\spaceskip=.24em plus .125em minus .10em\relax}\def\BIBentrySTDinterwordspacing{\BIBdecl}\def\BIBentryALTinterwordspacing{\BIBdecl}


\endgroup

\newcommand{\biospace}[1]{%
\par\smallskip\noindent\begin{minipage}{\columnwidth}
\noindent\makebox[1in][c]{\raisebox{-.5\height}{\includegraphics[height=1.22in]{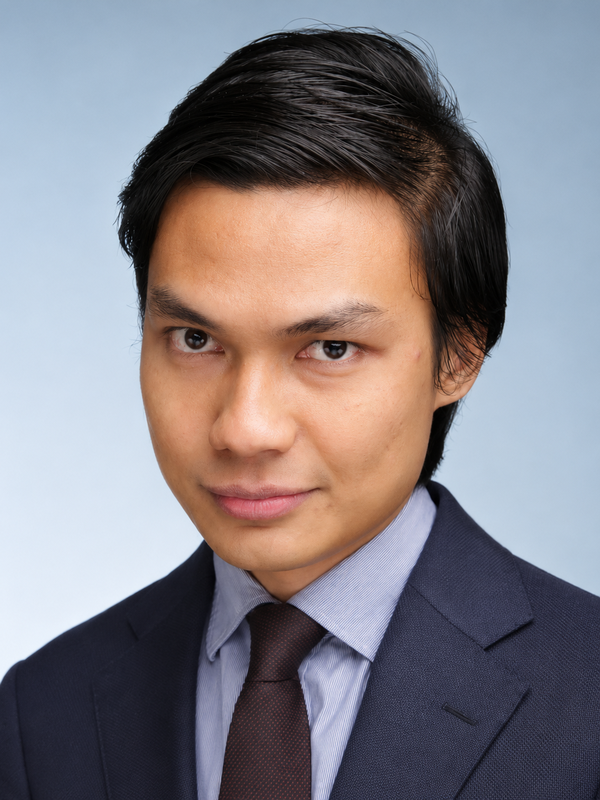}}}%
\hfill\begin{minipage}[c][1.26in][c]{\dimexpr\columnwidth-1.15in\relax}
\footnotesize\noindent\spaceskip=.24em plus .125em minus .11em\relax\textbf{#1} received his B.Eng. from the University of Indonesia (2014) and his M.Sc. (Systems and Control) from TU Delft (2017). He is a Senior Software Engineer working on calibration automation at NavVis GmbH. His doctoral research at FAU Erlangen-Nürnberg (Chair of Multimedia Communications and Signal Processing) focuses on deep learning for multi-modal self-calibration in autonomous driving.
\end{minipage}\end{minipage}\par}
\biospace{Arya Rachman}
\par\smallskip\noindent\begin{minipage}{\columnwidth}
\noindent\makebox[1in][c]{\raisebox{-.5\height}{\includegraphics[trim=1.2bp 0bp 1.2bp 0bp,clip,height=1.22in]{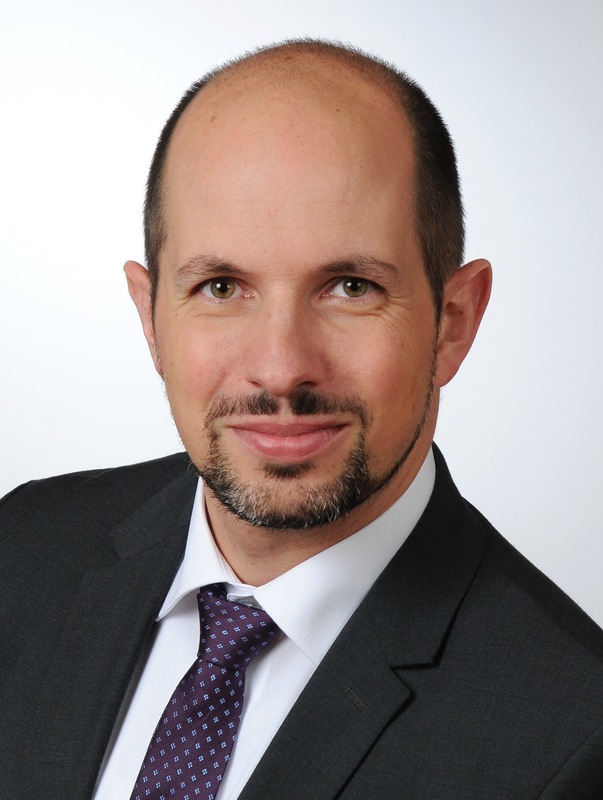}}}%
\hfill\begin{minipage}[c][1.26in][c]{\dimexpr\columnwidth-1.15in\relax}
\footnotesize\noindent\textbf{Jürgen Seiler} received his diploma in electrical engineering, electronics and information technology (2006), his doctorate (2011) and his habilitation (2018) from FAU Erlangen-Nürnberg. He is a senior scientist and lecturer at the Chair of Multimedia Communications and Signal Processing. His research interests include signal reconstruction and image and video coding.
\end{minipage}\end{minipage}\par
\par\smallskip\noindent\begin{minipage}{\columnwidth}
\noindent\makebox[1in][c]{\raisebox{-.5\height}{\includegraphics[trim=0bp 38.33333bp 0bp 0bp,clip,height=1.22in]{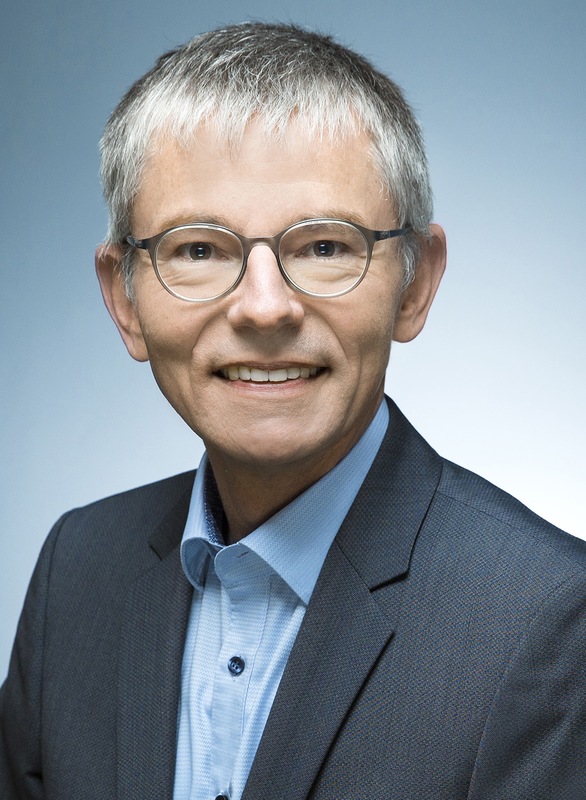}}}%
\hfill\begin{minipage}[c][1.26in][c]{\dimexpr\columnwidth-1.15in\relax}
\footnotesize\noindent\textbf{André Kaup} received his Dipl.-Ing. in 1989 and his Dr.-Ing. in 1995, both in electrical engineering from RWTH Aachen University. Since 2001, he has been a full professor at FAU Erlangen-Nürnberg, where he heads the Chair of Multimedia Communications and Signal Processing. His research interests include image and video coding and multimedia communication.
\end{minipage}\end{minipage}\par

\end{document}


\bstctlcite{shortlists}
\frenchspacing

\renewcommand{\thetable}{S\arabic{table}}
\renewcommand{\thefigure}{S\arabic{figure}}
\renewcommand{\theequation}{S\arabic{equation}}

\title{Supplementary Material\\[.4ex]\large Towards Generalizable and Explainable End-to-End Sensor Self-Calibration for Safer Vehicle Perception}

\author{Arya Rachman, Jürgen Seiler, and André Kaup}

\markboth{CaLiCaNet-T}{Supplementary Material}

\maketitle
\setlength{\abovedisplayskip}{5pt plus 2pt minus 1pt}
\setlength{\belowdisplayskip}{5pt plus 2pt minus 1pt}
\setlength{\abovedisplayshortskip}{2pt plus 1pt}
\setlength{\belowdisplayshortskip}{4pt plus 1pt minus 1pt}
\setlength{\dbltextfloatsep}{11pt plus 2pt minus 1pt}
\setlength{\textfloatsep}{11pt plus 2pt minus 1pt}

This supplement serves two purposes. The first is to provide the details necessary to reproduce our results, i.e., the implementation of the network architecture and coherence refinement, the training setup, and the evaluation protocols. The second is to support the findings of the main paper with further results: the correspondence and attribution results for each branch and dataset, the confidence intervals, the detailed results of the ablation studies, and a patch-masking experiment. The latter aims to verify if the predictions depend on the patches with the highest relevance. We also provide the source code, the trained network weights, and an online demo (see below).

\section*{Online Materials}
\begingroup
\setlength{\parskip}{0pt}
\newcommand{\resourcepanelrow}[1]{%
  \href{#1}{\makebox[.78131\columnwidth]{\rule{0pt}{.07952\columnwidth}}}}
\noindent
\rlap{\includegraphics[width=\columnwidth]{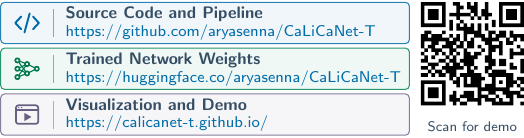}}%
\parbox[b]{\columnwidth}{\offinterlineskip
  \resourcepanelrow{https://github.com/aryasenna/CaLiCaNet-T}\\[.00795\columnwidth]
  \resourcepanelrow{https://huggingface.co/aryasenna/CaLiCaNet-T}\\[.00795\columnwidth]
  \resourcepanelrow{https://calicanet-t.github.io/}}%
\llap{\href{https://calicanet-t.github.io/}{\makebox[.19682\columnwidth]{\rule{0pt}{.25446\columnwidth}}}}\par
\endgroup

\section{Network Architecture}
\label{sec:supp_architecture}

\subsection{Implementation Details}\label{subsec:supp_implementation}

\begin{figure*}[!t]
  \centering
  \includegraphics[width=\textwidth]{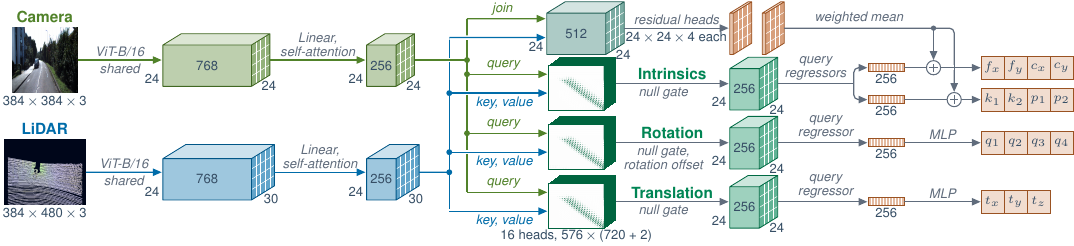}
  \caption{Feature dimensions of the network after the shared ViT backbone for the KITTI example in Fig.~6 of the main paper. Each branch has its own cross-attention. The attention maps show the average over the 16 heads. The null gate and the rotation offset are described in Section~\ref{subsec:supp_implementation}.}
  \label{fig:supp_dimensions}
\end{figure*}

The aim of this section is to provide the details necessary to reimplement the network shown in Fig.~2 of the main paper, and to explain why its two feature extractors share their weights. Fig.~\ref{fig:supp_dimensions} shows the dimensions of the features after the shared ViT backbone.

\subsubsection{Input}
For end-to-end calibration, we rectify the same camera image separately with the reference and perturbed intrinsic parameters, keeping the third radial distortion coefficient fixed. The LiDAR projection extends beyond both horizontal edges of the camera image, giving a $24\times30$ LiDAR patch grid and a $24\times24$ camera patch grid.

\subsubsection{Weight Sharing}
Zhang et al.~\cite{Zhang2020} reported lower focal length and distortion errors with their dual-Siamese network using an image pair compared to DeepCalib using a single image. Analogously, we share the weights of the two feature extractors since the camera and LiDAR capture the same environmental features from different points of view. In our previous work\cite[Table~II]{Rachman2023CaLiCa}, weight sharing reduced the validation loss for rotation by $21\%$. After the shared feature extractor, we apply self-attention to the features of each modality, followed by a residual connection and layer normalization.

\subsubsection{Null Gate}
The attention weights of a camera patch sum to one, even if no LiDAR patch corresponds to it (e.g., above the vertical field of view of the LiDAR). Therefore, each prediction branch uses a learned null gate, similar to the matchability score in LightGlue~\cite{Lindenberger2023}. For a camera patch $i$, we compute the null-gate value $g_i$ and the gated cross-attention output $\mathbf{z}_i$:
\begin{equation}
\begin{aligned}
g_i &= \sigma\bigl(\mathbf{w}_g^\top[\mathbf{x}_i^\top,\mathbf{o}_i^\top]^\top + b_g\bigr),\\
\mathbf{z}_i &= (1-g_i)\mathbf{o}_i + g_i\mathbf{b}_o,
\end{aligned}
\end{equation}
where $\sigma$ is the sigmoid function, $\mathbf{x}_i$ the camera feature, $\mathbf{o}_i$ the cross-attention output, and $\mathbf{b}_o$ the output-projection bias. We learn $\mathbf{w}_g$ and $b_g$ separately for each branch and initialize them with zero, so that $g_i=0.5$ at the start of the training. The gate also scales the attention weights on the LiDAR patches by $1-g_i$. The attention loss supervises the resulting weights (see \Cref{subsubsec:attention_loss}). The mean null attention weight is at most $2.2\%$ for patches with a valid projection and at least $69.7\%$ for patches without one (see \Cref{tab:supported_attribution}).

\subsubsection{Rotation Offset}
A rotation error shifts the projected LiDAR points in the image. Therefore, the rotation branch also uses the offset between a camera patch and the LiDAR patches it attends to. For each attention head $h$:
\begin{equation}
\mathbf{e}_i^h = \mathbf{S}\Bigl(\frac{\sum_j w_{ij}^h\mathbf{p}_j}{\sum_j w_{ij}^h} - \mathbf{p}_i\Bigr),
\end{equation}
where $\mathbf{p}_i$ and $\mathbf{p}_j$ are the patch positions, $w_{ij}^h$ is the attention weight, and $\mathbf{S}$ converts patches to degrees using the focal lengths. A learned projection maps the offsets and the sums $\sum_j w_{ij}^h$ of all heads to the feature dimension. We scale the result by $1-g_i$ and add it to $\mathbf{z}_i$.

\subsubsection{Query Regressors}
In each query regressor, a learned query attends to the patch features in two successive decoder layers to obtain a single feature vector. We add the query to the attention output by means of a residual connection\cite{He2016} before applying the feedforward network. For intrinsic calibration, separate residual heads refine the predictions of the camera matrix and distortion coefficients.

\subsection{Coherence Refinement}\label{subsubsec:coherence}

{\def\Cref#1{Table~II of the main paper}Yaw has the largest mean absolute rotation error on all three validation datasets in \Cref{tab:calib_accuracy}. Yaw was also the largest reported rotation component after the final LCCNet stage\cite{Lv2021}, for CMRNext and MDPCalib on KITTI’s right camera with reference intrinsics\cite[Table~II]{Bultmann2026}, and for CalibDepth in the comparison by Xiao et al.\cite{Xiao2023}.} A small yaw error shifts projected LiDAR returns laterally across superpixel boundaries, which motivates using the consistency of returns within each superpixel to refine yaw.

Following Calib-Anything~\cite{Luo2023a}, we score each superpixel using the consistency of its LiDAR returns (see Section~III-C of the main paper). Calib-Anything uses a predefined distance threshold for Euclidean clustering. As the density of LiDAR points projected onto the camera image varies across datasets, we use \ac{DBSCAN}~\cite{Ester1996} with an adaptive radius for the combined network. As we vary the yaw, LiDAR points initially projected outside the image may fall within it. We therefore extend the perturbed camera field of view by \begin{itemize} \item $6^\circ$ horizontally on each side ($5^\circ$ for the yaw sweep plus a $1^\circ$ margin), and \item $1^\circ$ vertically at the top and bottom. \end{itemize} Before downsampling each scan to one point per voxel of side length $0.1$~m, we retain only points within these limits at depths greater than $1$~m. We then set the radius to the 90th percentile of the distances to the ninth nearest neighbor in the downsampled point cloud.

\section{Training Details}
\label{sec:supp_training}

\subsection{Training Data and Schedule}

In this section, we explain how we select the frames, how we perturb the calibration, and how we adjust the learning rate during training. Further settings can be found in \Cref{tab:training_setup}.

\subsubsection{Dataset}
To implement cross-domain training (see Table~I of the main paper), we combined KITTI, Waymo, and nuScenes and mapped the intrinsic and extrinsic calibration parameters to each individual frame. We also use a non-destructive transform in our data loader that allows training-time data augmentation without pre-generation and heavy disk space consumption.

\subsubsection{Frame Selection}
Since consecutive frames depict largely the same scene, we select temporally separated frames for each four-frame window. For validation, we use intervals of approximately 10~s within the same KITTI drive (except for the random split used by BEVCalib) and 4.5--4.9~s within the same Waymo segment, depending on its duration. For nuScenes, we select one frame from each of four different scenes within the same recording log. For validation, each constructed window is evaluated once per epoch.

\subsubsection{Perturbation}
During vehicle operation, vibration and mechanical displacement can change the relative pose of the camera and LiDAR, making recalibration necessary\cite{Nagy2020,Peng2024}. To train the network for this condition, we introduce artificial miscalibration in the intrinsic and extrinsic parameters. The perturbation ranges cover small changes around the initial calibration as well as larger deviations, so that the network encounters a range of miscalibration during training. We sample each perturbation independently from the uniform distribution $\mathcal{U}(-a,a)$, where \[ a=\begin{cases} 5^\circ\text{ for } r_x,r_y,r_z,\quad 0.25\,\mathrm{m}\text{ for } t_x,t_y,t_z,\\ 10\%\text{ of the nominal dataset value for } f_x,f_y,c_x,c_y,\\ 0.05\text{ for } k_1,\quad 0.1\text{ for } k_2,\quad 0.01\text{ for } p_1,p_2. \end{cases} \] We convert the rotation vector $(r_x,r_y,r_z)$ to a rotation matrix using Rodrigues' formula.

The training perturbations are refreshed using different random seeds. The perturbations are initially kept fixed and are refreshed when validation performance improves. When validation performance stops improving, the perturbations are kept fixed until an improvement enables the refresh again.

\begin{table}[!t]
\caption{Training setup for CaLiCaNet-T.}
\label{tab:training_setup}
\centering
\footnotesize
\setlength{\tabcolsep}{2pt}
\begin{tabular*}{\columnwidth}{@{\extracolsep{\fill}}lcccc@{}}
\toprule
Setting & \multicolumn{4}{l@{}}{Value} \\ \midrule
Backbone & \multicolumn{4}{>{\raggedright\arraybackslash}p{.61\columnwidth}@{}}{Shared ViT-B/16, \acs{SWAG}~\cite{Singh2022SWAG}, fine-tuned on ImageNet-1K} \\
         & \multicolumn{4}{l@{}}{RGB $384\times384$, LiDAR $384\times480$ ($H\times W$)} \\
Parameters & \multicolumn{4}{l@{}}{92.6 million} \\
Training GPUs & \multicolumn{4}{l@{}}{RTX PRO 6000 Blackwell (96~GB) /} \\
 & \multicolumn{4}{l@{}}{RTX PRO 5000 Blackwell ($2\times48$~GB)} \\
Optimizer & \multicolumn{4}{l@{}}{AdamW, clip 5.0} \\
Rate multipliers & \multicolumn{4}{l@{}}{Rotation offset projection $10\times$} \\
 & \multicolumn{4}{l@{}}{Camera matrix and distortion heads $10\times$} \\
 & \multicolumn{4}{l@{}}{Null gate $50\times$, coherence heads $100\times$} \\
Schedule & \multicolumn{4}{l@{}}{\acs{WSD}, warmup from $0.5\times$ base learning rate,} \\
         & \multicolumn{4}{l@{}}{$(1-\sqrt{\cdot})$ cooldown 20\%} \\
Plateau trigger & \multicolumn{4}{l@{}}{250k samples and at least 6 epochs} \\
                & \multicolumn{4}{l@{}}{without an improvement of more than 0.5\%} \\
Window aggregation & \multicolumn{4}{l@{}}{4 frames, median (rot.), mean (trans./intr.)} \\
Attention supervision & \multicolumn{4}{l@{}}{True correspondence, all 3 branches} \\
Coherence loss & \multicolumn{4}{l@{}}{Every second single-frame batch} \\
Loss weights & \multicolumn{4}{l@{}}{4.1 / 3 / 10 (intr. / rot. / trans.)} \\
             & \multicolumn{4}{l@{}}{$\lambda_{\text{aux}}=1$, $\lambda_{\text{var}}=0.1$, $\lambda_{\text{coh}}=1$, $\lambda_{\text{reproj}}=33$} \\
Attention gradient share $s$ & \multicolumn{4}{l@{}}{0.27, median of the last 20 values of $\lambda_{\text{att}}$} \\
Yaw offset $a_y$ & \multicolumn{4}{l@{}}{$1^\circ$} \\
Random seed & \multicolumn{4}{l@{}}{42 (deterministic)} \\ \midrule
\end{tabular*}\par\nointerlineskip
\begin{tabular*}{\columnwidth}{@{\extracolsep{\fill}}l*{4}{>{\centering\arraybackslash}p{.146\columnwidth}}@{}}
Network & Combined & KITTI & nuScenes & Waymo \\ \midrule
Epoch cap & 44 & 235 & 355 & 63 \\
Warmup (epochs) & 0.69 & 3.71 & 5.62 & 1 \\
Global batch size & 32 & 16 & 16 & 16 \\
Base learning rate ($10^{-5}$) & 2.83 & 2 & 2 & 2 \\
Window loss $\lambda_{\text{win}}$ & 0.5 & 1 & 1 & 1 \\
Steps per window & 1 & 2 & 2 & 2 \\ \midrule
Parameter $p$ & $f_x$ & $f_y$ & $c_x$ & $c_y$ \\
Scale $s_p$ & 0.01 & 0.01 & 0.01 & 0.01 \\
Weight $w_p$ & 14.7 & 6.3 & 7.5 & 14.0 \\ \midrule
Parameter $p$ & $k_1$ & $k_2$ & $p_1$ & $p_2$ \\
Scale $s_p$ & 20 & 10 & 200 & 200 \\
Weight $w_p$ & 6.4 & 5.5 & 1.8 & 1.9 \\ \midrule
Parameter $p$ & $t_x$ & $t_y$ & $t_z$ & \\
Scale $s_p$ & 1 & 1 & 1 & \\
Weight $w_p$ & 5.7 & 7.7 & 4.3 & \\
\bottomrule
\end{tabular*}
\end{table}

\acreset{WSD}

\subsubsection{Learning Rate Schedule}
The combined network is trained using AdamW~\cite{Loshchilov2019} and a \ac{WSD} learning-rate schedule~\cite{Hagele2024} (see \Cref{tab:training_setup}). After the warmup, we keep the learning rate constant. The cooldown starts when the validation performance stops improving (plateau) or, at the latest, for the last $20\%$ of the epoch cap. We reset the plateau counter if the validation \ac{MAE} of rotation or translation, or the intrinsic loss where applicable, improves by more than $0.5\%$ over its respective best value. For the combined network, we use the arithmetic mean of the three dataset-specific values for each metric. Once the plateau criterion is met, we restore the best checkpoint for cooldown.

\subsection{Loss Functions}

In this section, we provide the loss functions of Section~III-C of the main paper in the form used for training. The settings can be found in \Cref{tab:training_setup}.

\subsubsection{Calibration Losses}
For the intrinsic parameters and the translation, we use
\[
L=\frac{1}{N}\sum_{p} w_p\,H\bigl(s_p(\hat{\theta}_p-\theta_p)\bigr),
\]
where $H$ is the Huber loss, $s_p$ the scale, $w_p$ the weight of parameter $p$, and $N$ the number of network outputs (nine for the intrinsic parameters, including one unused output, and three for the translation). We set $w_p$ empirically, based on the loss contributions and validation errors of an early training run with $5\%$ of the training data.

\subsubsection{Reprojection Loss}
With $E=\widehat{\Delta R}\,\Delta R^{\top}$, the normalized residual of a LiDAR point $\mathbf{x}_i$ is
\[
\begin{aligned}
\mathbf{e}_i(E,\hat{\mathbf{t}},\hat{K})&=F^{-1}\bigl[\pi\bigl(\hat{K},E(\mathbf{x}_i-\mathbf{t})+\hat{\mathbf{t}}\bigr)-\pi(K,\mathbf{x}_i)\bigr],\\
L_{\text{reprojection}}&=\operatorname*{mean}_i\bigl[\rho\bigl(\mathbf{e}_i(\operatorname{sg}(E),\hat{\mathbf{t}},\hat{K})\bigr)+\rho\bigl(\mathbf{e}_i(E,\mathbf{t},K)\bigr)\bigr],
\end{aligned}
\]
where $F=\operatorname{diag}(f_x,f_y)$, $\pi$ is the projection, $\mathbf{t}$ the perturbed translation, $\rho$ the smooth-$L_1$ penalty, and $\operatorname{sg}(\cdot)$ stops the gradient. Therefore, the predicted rotation cannot compensate for errors in the other parameters.

\subsubsection{Attention Loss}\label{subsubsec:attention_loss}
For the matched patches $\mathcal{M}$ and the patches without LiDAR points $\mathcal{U}$, we use
\[
\begin{aligned}
L_{\text{attention}}&=-\sum_{b}\Bigl[\frac{1}{|\mathcal{M}|}\sum_{i\in\mathcal{M}}\sum_{j}G_{ij}\log w_{ij}\\
&\qquad\qquad+\frac{1}{|\mathcal{U}|}\sum_{i\in\mathcal{U}}\log w_{\text{null},i}\Bigr],\\
\lambda_{\text{att}}&=\frac{s}{1-s}\,\frac{\|\nabla L_{\text{task}}\|}{\|\nabla L_{\text{attention}}\|},
\end{aligned}
\]
where $b$ denotes the branch, $w_{ij}$ the attention weight between camera patch $i$ and LiDAR patch $j$ after the null gate, averaged over all heads, $w_{\text{null},i}=1-\sum_j w_{ij}$ the null attention weight, $G_{ij}$ the normalized Gaussian target, and $s$ the share of the attention loss in the gradient of the shared backbone. $L_{\text{task}}$ excludes the reprojection, coherence, and window losses.

\subsubsection{Coherence Loss}
For yaw, we standardize the coherence curve $S_f$ of each frame and use
\[
\begin{aligned}
p_f(\delta)&=\operatorname{softmax}_{\delta}\bigl(\tau\tilde{S}_f(\delta)\bigr),\\
L_{\text{yaw}}&=-\log p_f^{\text{ref}}(0)-\log p_f^{\text{est}}(\delta_Y^\ast),
\end{aligned}
\]
where $\tau$ is learned, and ref and est denote the reference calibration and the network estimate. We round $\delta_Y^\ast$ to the nearest trial offset and omit the second term if it lies outside the sweep.

\subsubsection{Window Loss}
To train only the superpixel weights for yaw, we use a second four-frame window with
\[
r_{y,f}=r_y+\varepsilon_f,\quad \varepsilon_f\sim\mathcal{U}(-a_y,a_y),\quad f=1,\ldots,4,
\]
for the combined network, the nuScenes end-to-end network, and the extrinsic-only networks in Table~III of the main paper.

\section{Explainability}
\label{sec:supp_explainability}

\label{subsec:explainability}

The aim of this section is to explain how we compute the correspondences and attribution maps in Fig.~6 of the main paper, and to verify if the predictions depend on the regions with the highest relevance.

\begin{figure}[!t]
  \centering
  \includegraphics[width=.85\columnwidth]{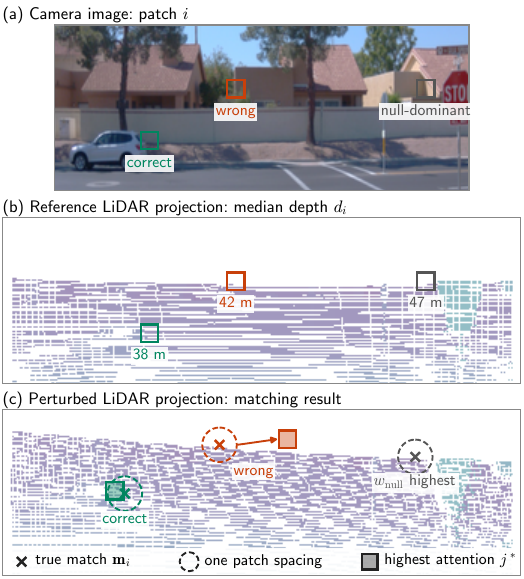}
  \caption{Correspondence criterion for three patches of a Waymo frame (rotation branch). The median LiDAR depth $d_i$ on the viewing ray of patch $i$ gives the true match $\mathbf{m}_i$ in the perturbed projection. A match is correct if the center of the LiDAR patch with the highest attention lies within one patch spacing of $\mathbf{m}_i$ (16~px of the network input). If the null attention weight $w_{\text{null}}$ is the highest, the patch is null-dominant.}
  \label{fig:correspondence_criterion}
\end{figure}

\begin{figure*}[!t]
  \centering
  \includegraphics[width=.85\textwidth]{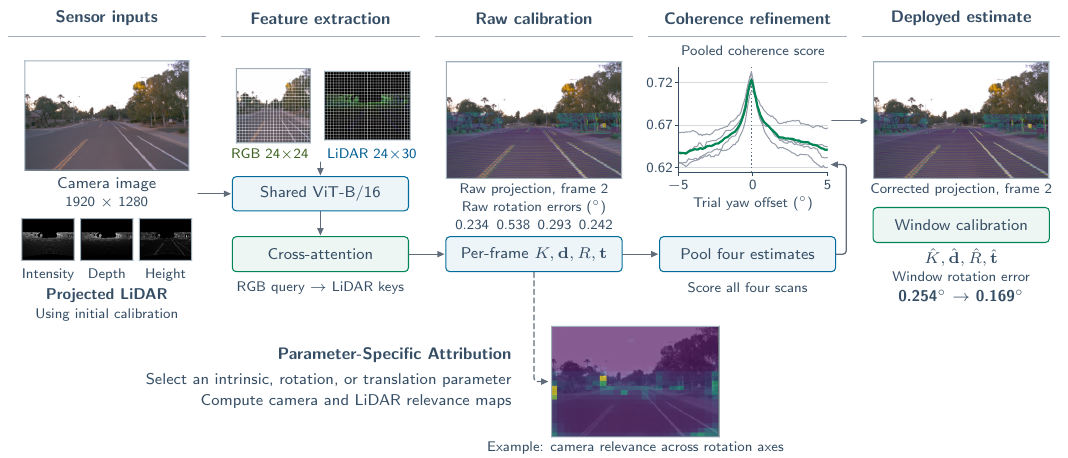}
  \caption{Calibration and attribution workflow for a four-frame validation window using the network trained on Waymo. We report the geodesic rotation error. The shared ViT and cross-attention produce per-frame calibration estimates. We pool the four estimates and refine the rotation by means of coherence while keeping the translation and intrinsic parameters fixed. The raw and corrected overlays use the same frame and reference intrinsics for display. The dashed branch shows attribution for a selected raw output parameter.}
  \label{fig:attention_map}
\end{figure*}

\subsection{Correspondence Criterion}

\label{subsubsec:correspondence}

As shown in \Cref{fig:correspondence_criterion}, the true match $\mathbf{m}_i$ of camera patch $i$ is
\[
\mathbf{m}_i=\pi\bigl(K',\Delta R\,(d_i\mathbf{q}_i-\mathbf{t}_{\mathrm{ref}})+\mathbf{t}\bigr),
\]
where $\mathbf{q}_i$ is the viewing ray of the patch center, $K'$ the perturbed camera matrix, and $\mathbf{t}_{\mathrm{ref}}$ and $\mathbf{t}$ the reference and perturbed translations. With $j^\ast=\operatorname*{argmax}_j w_{ij}$ and the center $\mathbf{g}_{j^\ast}$ of LiDAR patch $j^\ast$, a match is correct if
\[
w_{ij^\ast}>w_{\text{null},i}\quad\text{and}\quad\|\mathbf{g}_{j^\ast}-\mathbf{m}_i\|\leq 1~\text{patch}.
\]
The projection is valid if $\mathbf{m}_i$ lies within the projected LiDAR image and at least five pixels ($2\%$) of the reference patch are occupied.

\begin{table*}[!t]
\caption{Camera--LiDAR correspondence and parameter-specific attribution.}
\label{tab:supported_attribution}
\centering\footnotesize
\setlength{\tabcolsep}{0pt}\renewcommand{\arraystretch}{1.08}
\begin{tabular}{@{}wl{.27\textwidth}*{3}{wc{.0784\textwidth}}@{\hspace{.012\textwidth}}*{3}{wc{.0784\textwidth}}@{\hspace{.012\textwidth}}*{3}{wc{.0784\textwidth}}@{}}
\toprule
Combined model & \multicolumn{3}{c}{KITTI} & \multicolumn{3}{c}{nuScenes} & \multicolumn{3}{c}{Waymo} \\
\cmidrule(lr){2-4}\cmidrule(lr){5-7}\cmidrule(lr){8-10}
8 frames per dataset & Rotation & Translation & Intrinsics & Rotation & Translation & Intrinsics & Rotation & Translation & Intrinsics \\
\midrule
\multicolumn{10}{@{}l}{\itshape Share of patches / share of positive camera relevance [\%] (valid projections only)} \\
Correct ($\leq 1$ patch spacing) & 96.1 / 96.6 & 95.6 / 95.5 & 96.0 / 94.3 & 95.7 / 96.1 & 96.1 / 97.6 & 96.5 / 95.3 & 83.1 / 84.4 & 82.5 / 81.6 & 82.6 / 82.9 \\
Wrong ($>1$ patch spacing) & 2.0 / 1.9 & 2.4 / 2.4 & 2.3 / 2.9 & 1.3 / 1.3 & 1.4 / 0.8 & 1.2 / 1.7 & 16.4 / 15.1 & 17.0 / 18.0 & 16.9 / 16.8 \\
Null-dominant & 1.9 / 1.5 & 2.0 / 2.1 & 1.7 / 2.9 & 2.9 / 2.6 & 2.5 / 1.5 & 2.2 / 3.0 & 0.6 / 0.5 & 0.6 / 0.4 & 0.4 / 0.3 \\
\addlinespace[2.2pt]
\multicolumn{10}{@{}l}{\itshape Share of patches / share of positive camera relevance [\%] (full camera grid)} \\
LiDAR points, no valid projection & 2.9 / 3.9 & 2.9 / 2.9 & 2.9 / 5.8 & 14.0 / 18.5 & 14.0 / 18.2 & 14.0 / 20.6 & 0.3 / 0.6 & 0.3 / 0.3 & 0.3 / 0.2 \\
\addlinespace[1.6pt]
\begin{tabular}[c]{@{}l@{}}No LiDAR points in the\\reference projection\end{tabular} & 35.1 / 10.1 & 35.1 / 10.5 & 35.1 / 44.1 & 27.3 / 10.0 & 27.3 / 7.9 & 27.3 / 35.1 & 44.6 / 10.2 & 44.6 / 9.7 & 44.6 / 35.3 \\
\midrule
\begin{tabular}[c]{@{}l@{}}Mean null attention weight\\{}[\%, valid / invalid projection]\end{tabular} & 1.4 / 92.5 & 1.5 / 92.8 & 1.2 / 92.5 & 2.2 / 69.7 & 2.0 / 70.3 & 1.9 / 70.3 & 0.4 / 98.9 & 0.4 / 98.9 & 0.4 / 99.0 \\
\bottomrule
\end{tabular}\par\smallskip
\begin{tabular}{@{}wl{.27\textwidth}*{2}{wc{.1176\textwidth}}@{\hspace{.012\textwidth}}*{2}{wc{.1176\textwidth}}@{\hspace{.012\textwidth}}*{2}{wc{.1176\textwidth}}@{}}
\toprule
Validation window & \multicolumn{2}{c}{KITTI} & \multicolumn{2}{c}{nuScenes} & \multicolumn{2}{c}{Waymo} \\
\cmidrule(lr){2-3}\cmidrule(lr){4-5}\cmidrule(lr){6-7}
Two four-frame windows & First & Second & First & Second & First & Second \\
\midrule
\begin{tabular}[c]{@{}l@{}}Correct rotation matches\\{}[\% of valid projections]\end{tabular} & 97.0 & 95.2 & 95.2 & 96.2 & 66.6 & 99.5 \\
Mean raw geodesic error [\si{\degree}] & 0.349 & 0.221 & 0.356 & 0.391 & 0.679 & 0.289 \\
Mean raw translation axis MAE [cm] & 1.05 & 0.90 & 0.82 & 0.84 & 2.31 & 0.75 \\
Raw $f_x$ / $f_y$ MAE [\% nominal] & 0.55 / 0.75 & 0.43 / 0.34 & 0.26 / 0.17 & 0.21 / 0.28 & 0.65 / 1.04 & 0.80 / 0.36 \\
Raw $c_x$ / $c_y$ MAE [\% nominal] & 0.41 / 1.10 & 0.22 / 0.49 & 0.07 / 0.55 & 0.34 / 1.35 & 0.27 / 0.64 & 1.05 / 1.72 \\
\bottomrule
\end{tabular}
\end{table*}

\subsection{Relevance Propagation}

In Section~III-D of the main paper, $R^m$ relates the relevance at the fusion input to the input patches of modality $m$. We compute it from the raw per-frame estimate (see \Cref{fig:attention_map}). Chefer et al.\cite{Chefer2021MM} also propagate the relevance through the cross-attention layers. Since the gated cross-attention of CaLiCaNet-T has no residual connection, their rule does not apply. Therefore, we start at the fusion input and propagate only through the 12 ViT layers and the subsequent self-attention layer:
\[
\begin{aligned}
\bar{A}^{(l)}&=\frac{1}{H}\sum_{h}\max\Bigl(0,A_h^{(l)}\odot\frac{\partial|\hat{\theta}_j|}{\partial A_h^{(l)}}\Bigr),\\
R^{(l)}&=R^{(l-1)}+\bar{A}^{(l)}R^{(l-1)},\quad R^{(0)}=I,\quad l=1,\ldots,13,\\
R^m&=I+\operatorname{norm}\bigl(R^{(13)}-I\bigr),
\end{aligned}
\]
where $A_h^{(l)}$ is the attention matrix of head $h$ in layer $l$, $H$ the number of heads, $\odot$ the element-wise multiplication, and $\operatorname{norm}(\cdot)$ scales each nonzero row to unit sum. We remove the class token before the last layer. For visualization, we normalize the relevance scores $r_i^m$ of each map:
\[
\tilde{r}_i^m=\frac{\max(0,r_i^m)}{\sum_k\max(0,r_k^m)}.
\]
Therefore, the maps show the distribution of relevance within each modality, but not the prediction confidence or the relative contribution of the two modalities.

\subsection{Relevance by Image Region}

The aim of this analysis is to understand which image regions each prediction relies on. We use the same 24 frames as for the attribution analysis in the main paper.

\subsubsection{Image Edges}
In Fig.~6(b) of the main paper, we observe a higher relevance of the image edges for intrinsic calibration compared to rotation. An error in the radial distortion coefficient $k_1$ results in a displacement proportional to $r^3$, compared to $r^5$ for $k_2$, where $r$ is the distance from the principal point in normalized image coordinates. Therefore, we expect the relevance to increase toward the image edges, and more so for $k_2$. The 25\% of patches with the largest $r$ account on average for 45.6\% of the camera relevance for $k_1$ and 61.9\% for $k_2$, compared to 24.8\% for rotation.

\subsubsection{Correct and Wrong Matches}
For patches with a valid projection, we compare the share of the relevance with the share of the patches (see \Cref{tab:supported_attribution}). For correct, wrong, and null-dominant patches, the two shares differ by at most 1.7 percentage points. Therefore, the relevance alone does not indicate if a match is correct.

\subsubsection{Correct Matches and Calibration Error}
The lower percentage of correct matches on Waymo is due to one of the two windows, in which 66.6\% of the rotation matches are correct, compared to 99.5\% in the other. The raw rotation error of this window is also higher ($0.679^\circ$ compared to $0.289^\circ$). However, two windows per dataset are not sufficient to establish a relationship between correct matches and calibration error. Therefore, we also evaluate the 48 windows per dataset used in \Cref{subsec:patch_masking}. A higher percentage of correct matches corresponds to a lower raw rotation MAE, with a partial Spearman correlation, controlling for the perturbation magnitude, of $-0.28$ on KITTI (95\% CI $[-0.50, -0.01]$), $-0.62$ on nuScenes ($[-0.79, -0.34]$), and $-0.67$ on Waymo ($[-0.81, -0.46]$). After aggregation and coherence refinement, the confidence interval excludes zero only on Waymo ($-0.37$, $[-0.61, -0.08]$).

\subsection{Effect of Patch Masking}
\label{subsec:patch_masking}

This experiment aims to verify if the predictions depend on the patches with the highest relevance. If so, masking these patches should change the prediction more than masking other patches.

\subsubsection{Masking}
\begin{figure*}[!t]
\centering
\includegraphics[width=.9\textwidth]{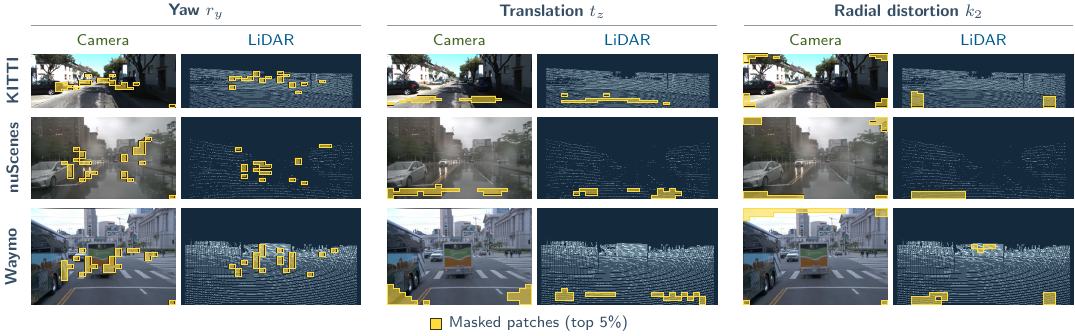}
\par\smallskip
{\centering\footnotesize\setlength{\tabcolsep}{2pt}
\begin{tabular*}{.9\textwidth}{@{\extracolsep{\fill}}lcccccc@{}}
\toprule
& \multicolumn{3}{c}{Camera} & \multicolumn{3}{c}{LiDAR} \\
\cmidrule(lr){2-4}\cmidrule(l){5-7}
Prediction & KITTI & nuScenes & Waymo & KITTI & nuScenes & Waymo \\
\midrule
Rotation & 77.7 / 87.5 & 72.7 / 89.7 & 76.7 / 89.3 & 83.3 / 82.6 & 80.4 / 84.7 & 82.6 / 81.4 \\
Translation & 56.2 / 76.7 & 49.1 / 73.8 & 40.5 / 70.0 & 90.6 / 92.2 & 80.9 / 89.9 & 76.9 / 80.0 \\
Intrinsics & 69.6 / 79.1 & 84.9 / 92.8 & 74.7 / 89.8 & 73.8 / 72.3 & 75.7 / 79.2 & 74.6 / 79.0 \\
\bottomrule
\end{tabular*}\par}
\smallskip
\caption{Masked camera and LiDAR patches (yellow) for $r_y$, $t_z$, and $k_2$ in one validation frame from each dataset. The table shows the results for all 14 calibration parameters over 576 frames.}
\label{fig:patch_masking}
\end{figure*}

We use 48 additional validation windows (192 frames) per dataset. For each of the 14 calibration parameters, we mask the 5\% most relevant patches in the camera and LiDAR inputs of the combined network separately (see \Cref{fig:patch_masking}). We replace the selected image pixels with the ImageNet mean RGB values and set the selected LiDAR pixels to zero. We exclude completely black image patches and LiDAR patches without projected points, since masking them would remove no information.

\subsubsection{Comparison}
We compare the absolute change of the prediction when masking the most relevant patches with two alternatives, each with the same number of patches:
\[
\begin{aligned}
|\Delta\hat{\theta}_j|_{\text{high}}&>\frac{1}{3}\sum_{n=1}^{3}|\Delta\hat{\theta}_j|_{\text{random},n}&&\text{(first value in the table)},\\
|\Delta\hat{\theta}_j|_{\text{high}}&>|\Delta\hat{\theta}_j|_{\text{low}}&&\text{(second value)}.
\end{aligned}
\]
The table gives the percentage of comparisons in which each condition is met.

\subsubsection{Results}
Over all 16,128 comparisons (576 frames, 14 parameters, and two inputs), masking the most relevant patches results in a larger change than random masking in 74.2\% of the cases. Averaged over the parameters of each branch, the exception is translation when we mask camera patches. The percentage is 49.1\% on nuScenes (95\% CI $[43.2, 54.5]\%$), i.e., similar to random masking, and 40.5\% on Waymo (95\% CI $[35.6, 45.7]\%$). This can be explained by the fact that the translation estimate depends mainly on the LiDAR input. Masking the most relevant camera patches changes the translation by a median of only 0.7 to 1.0~mm, compared to 8.4 to 27.1~mm for LiDAR patches. For yaw, the changes are similar for both inputs ($0.30^\circ$ to $0.39^\circ$ and $0.28^\circ$ to $0.39^\circ$). This is consistent with the fact that the displacement caused by a translation error depends on the depth, which the LiDAR input provides but the RGB image does not. Since we normalize the maps separately for each modality, the camera relevance for translation does not show that its overall effect is small.

\section{Additional Evaluation}
\label{sec:supp_evaluation}

The aim of this section is to verify if the improvements reported in the main paper are statistically reliable, and to provide the details necessary to repeat the comparisons.

\subsection{Calibration Accuracy}

\noindent\textit{Authors' note regarding accuracy as compared to the state of the art:}\par\nobreak\vskip 4pt
\noindent\hbox{\color[gray]{0.60}\vrule width 1pt\hskip 7pt\color{black}%
\begin{minipage}{\dimexpr\columnwidth-8pt\relax}\small
After five stages, LCCNet achieves a lower translation MAE on KITTI (0.63~cm compared to 0.86~cm for our extrinsic-only network). The difference is 2.3~mm, and both values are below the range accuracy of 2~cm specified for individual LiDAR measurements (see Section~II of the main paper). At this level, we do not aim for the lowest error alone, but also consider explainability a design objective. To this end, we dedicate part of the training objective to supervising the camera--LiDAR correspondences, instead of minimizing the calibration error only.
\end{minipage}}\par
\vskip 4pt

\subsubsection{Confidence Intervals}
Neighboring windows show similar scenes, so their errors are not independent. Therefore, for the comparison in Table~II of the main paper, we resample groups of windows instead of individual windows: 110 blocks of ten consecutive windows on KITTI, 149 scenes on nuScenes (using the scene of the first frame), and 202 segments on Waymo. In each of 10,000 draws, we use the same windows for both networks and retain the original dataset weights for the combined validation set. \Cref{tab:paired_intervals} gives the 95\% confidence intervals for the relative error reduction of the combined network compared to the dataset-specific networks.
\begin{table}[H]
\caption{95\% confidence intervals for the relative error reduction (\%).}
\label{tab:paired_intervals}
\centering\small
\begin{tabular*}{\columnwidth}{@{\extracolsep{\fill}}lccc@{}}
\toprule
Dataset & Rotation & Translation & Reprojection \\
\midrule
KITTI & $[32.0,38.1]$ & $[28.7,33.5]$ & $[31.3,37.6]$ \\
nuScenes & $[4.2,10.5]$ & $[10.1,15.4]$ & $[2.1,9.6]$ \\
Waymo & $[6.2,14.7]$ & $[16.3,21.4]$ & $[-0.4,8.2]$ \\
\midrule
All & $[8.3,15.5]$ & $[17.2,21.6]$ & $[1.4,9.2]$ \\
\bottomrule
\end{tabular*}
\end{table}

For rotation and translation, the intervals remain above zero on all three datasets. For the reprojection error, the interval includes zero on Waymo. On nuScenes, the four frames of each window belong to different scenes of the same recording session. If we resample the 17 sessions instead of the scenes, the interval for the reprojection error widens to $[-2.7,12.9]$\% and also includes zero.

\subsubsection{PandaSet}
In each scene, we form seven validation windows from the frames
\[
\{50+k,\;57+k,\;64+k,\;71+k\},\quad k=0,\ldots,6,
\]
so that the frames within a window are temporally separated. The exception is scene 054, in which several frames have the same camera timestamp. For each such timestamp, we retain the camera--LiDAR pair with the smallest time difference, which leaves two validation windows. For fine-tuning, we use AdamW, a batch size of 16, and a base learning rate of $2\times10^{-5}$.

\begin{table*}[!t]
\caption{Dataset splits and evaluation protocols.}
\label{tab:extrinsic_protocols}
\centering\small
\setlength{\tabcolsep}{0pt}
\renewcommand{\arraystretch}{1.14}
\textit{Extrinsic-only calibration (Table~III of the main paper)}\par\smallskip
\begin{tabular}{@{}wl{.245\textwidth}wc{.207\textwidth}wc{.138\textwidth}wc{.228\textwidth}wc{.182\textwidth}@{}}
\toprule
& \multicolumn{3}{c}{\textbf{KITTI}} & \textbf{nuScenes} \\
\cmidrule(lr){2-4}\cmidrule(l){5-5}
& \multicolumn{2}{c}{LCCNet protocol} & BEVCalib protocol & Official split \\
\cmidrule(lr){2-3}\cmidrule(lr){4-4}\cmidrule(l){5-5}
Our training split & \multicolumn{2}{c}{Remaining available raw drives} & 80\% of frames\textsuperscript{a} & 700 scenes \\
Validation split & \multicolumn{2}{c}{Odometry sequence 00} & Remaining 20\% & 150 scenes \\
Our training frames & \multicolumn{2}{c}{42,606} & 34,841 & 28,130 \\
Validation frames & \multicolumn{2}{c}{4,539} & 8,711 & 6,019 \\
Frames evaluated & \multicolumn{2}{c}{4,400} & 7,328 & 5,940 (149 scenes) \\
Four-frame windows & \multicolumn{2}{c}{1,100} & 1,832 & 1,485 \\
\midrule
Per-frame calibration & LCCNet, CMRNext & DST-Calib & BEVCalib & BEVCalib \\
Four-frame calibration & Calib-Anything, ours & Ours & Ours & Ours \\
\cmidrule(r){1-1}\cmidrule(lr){2-2}\cmidrule(lr){3-3}\cmidrule(lr){4-4}\cmidrule(l){5-5}
Rotation representation & Rotation vector & Euler angles & Rotation vector & Rotation vector \\
Rotation range $(x,y,z)$ [$^\circ$] & $(\pm5,\pm5,\pm5)$ & $(\pm1,\pm1,\pm3)$ & $(\pm5,\pm5,\pm5)$ & $(\pm5,\pm5,\pm5)$ \\
Translation range $(x,y,z)$ [cm] & $(\pm25,\pm25,\pm25)$ & $(\pm30,\pm10,\pm10)$ & $(\pm25,\pm25,\pm25)$ & $(\pm25,\pm25,\pm25)$ \\
\bottomrule
\end{tabular}\par
\smallskip
\begin{minipage}{\textwidth}\footnotesize
\textsuperscript{a}\,For the BEVCalib protocol, we randomly split the frames of KITTI odometry sequences 00--21 (seed 114514). Starting from the weights obtained under the LCCNet protocol, we train our network on the BEVCalib training split.\\
We sample each perturbation component independently from a uniform distribution. We apply the same perturbation to all four frames in each window and keep the intrinsic parameters fixed.
\end{minipage}
\par\medskip
\textit{End-to-end calibration on PandaSet (Table~II of the main paper)}\par\smallskip
\begin{tabular*}{\textwidth}{@{\extracolsep{\fill}}lcccc@{}}
\toprule
PandaSet (103 scenes) & Fine-tuning split & Validation split & Frames evaluated & Four-frame windows \\
\midrule
Zero-shot & --- & Frames 50--79 (3,068) & 2,864 & 716 \\
Fine-tuned & Frames 0--49 (5,113) & Frames 50--79 (3,068) & 2,864 & 716 \\
\bottomrule
\end{tabular*}
\end{table*}

\subsubsection{Extrinsic-Only Calibration}
\Cref{tab:extrinsic_protocols} gives the dataset splits and perturbation ranges for Table~III of the main paper. For Calib-Anything, we use masks from the \ac{SAM} ViT-L and set the search range to the perturbation range of $\pm5^\circ$ and $\pm0.25$~m.

\subsection{Ablation Studies}

The aim of these experiments is to understand why the effect of the refinement on yaw differs between datasets and sensor rigs (see Table~IV of the main paper) and how the number of frames and the auxiliary loss influence the calibration accuracy.

\subsubsection{Error Computation}
For each window, we compare the Euler angles of the estimated rotation perturbation before and after refinement with those of the applied perturbation. In Table~II of the main paper, we compute the errors from the Euler angles of $R\bar{R}^{\top}$. Therefore, the values in the two tables differ slightly.

\subsubsection{End-of-Line Calibration}
We determine $T$ and $\sigma_n$ in~(8) of the main paper on the 520 windows excluded from the evaluation (see \Cref{tab:cx_parameters}). We set $T$ to the 90th percentile of $|\hat{c}_x-c_x^0|$, i.e., we reject 10\% of the network estimates on these windows, and $\sigma_n$ to the root mean square error of $\hat{c}_x$. We set $\sigma_0$ to the simulated drift of 5~px. If the network estimate is not rejected, its weight is
\[
w=\frac{\sigma_0^2}{\sigma_n^2+\sigma_0^2}.
\]
On Waymo, the network estimate of $c_x$ is less accurate and receives a weight of only 0.14. This is consistent with the larger reduction in yaw MAE on Waymo compared to KITTI and nuScenes.
\begin{table}[H]
\caption{Parameters of the $c_x$ refinement.}
\label{tab:cx_parameters}
\centering\small
\begin{tabular*}{\columnwidth}{@{\extracolsep{\fill}}lccc@{}}
\toprule
Dataset & $T$ [px] & $\sigma_n$ [px] & Weight $w$ \\
\midrule
KITTI & 7.72 & 2.36 & 0.82 \\
nuScenes & 7.55 & 2.48 & 0.80 \\
Waymo & 21.49 & 12.17 & 0.14 \\
\bottomrule
\end{tabular*}
\end{table}

For the confidence intervals of the change in yaw MAE, we resample the 149 scenes on nuScenes and 106 blocks of consecutive windows on KITTI (10 per block, four in the last).

\subsubsection{Unseen Sensor Rigs}
\Cref{tab:unseen_segments} gives the yaw MAE for each of the six Waymo segments recorded with unseen sensor rigs. Since a single segment can dominate the average, we repeat the comparison between seen and unseen sensor rigs by omitting one of the six segments at a time. With coherence refinement, the absolute difference in yaw MAE between the two groups decreases in all six cases, by $0.071^\circ$ to $0.179^\circ$. Therefore, the result does not depend on a single segment.
\begin{table}[!t]
\caption{Yaw MAE [$^\circ$] for unseen sensor rigs (49 windows per segment).}
\label{tab:unseen_segments}
\centering\small
\begin{tabular*}{\columnwidth}{@{\extracolsep{\fill}}lcc@{}}
\toprule
Waymo segment & Refinement off & Refinement on \\
\midrule
11387395\ldots & \textbf{0.277} & 0.288 \\
11660186\ldots & 0.549 & \textbf{0.316} \\
12134738\ldots & 0.400 & \textbf{0.221} \\
14576961\ldots & 0.244 & \textbf{0.229} \\
17791493\ldots & 0.860 & \textbf{0.152} \\
93362118\ldots & 0.503 & \textbf{0.162} \\
\bottomrule
\end{tabular*}
\end{table}

\subsubsection{Number of Frames}
This experiment aims to verify if the calibration accuracy improves with the number of frames used for each estimate. We use the combined network and the same 12,469 windows as in Table~II of the main paper. Since the network processes each frame separately, we evaluate each window as four single frames, as two pairs, and as a complete window. Therefore, all three settings use the same frames and perturbations. For each estimate, we compute the coherence curve only from the frames used, and we average the errors over all estimates from the same window.

\Cref{tab:frame_count} shows that the errors decrease on all three datasets, both from one to two frames and from two to four frames. Across all windows, using four frames instead of one reduces the average rotation MAE and the average translation MAE by 27\% each. The reduction from two to four frames is smaller than that from one to two frames. Note that we use the same network weights in all three settings and did not evaluate more than four frames.
\begin{table}[!t]
\caption{MAE for different numbers of frames.}
\label{tab:frame_count}
\centering\small
\begin{tabular*}{\columnwidth}{@{\extracolsep{\fill}}lcccc@{}}
\toprule
Dataset & Frames & $r_y$ [$^\circ$] & Rotation [$^\circ$] & Translation [cm] \\
\midrule
KITTI & 1 & 0.240 & 0.170 & 1.51 \\
& 2 & 0.175 & 0.125 & 1.15 \\
& 4 & \textbf{0.133} & \textbf{0.097} & \textbf{0.88} \\
\addlinespace[2pt]
nuScenes & 1 & 0.457 & 0.263 & 1.14 \\
& 2 & 0.307 & 0.189 & 0.90 \\
& 4 & \textbf{0.190} & \textbf{0.130} & \textbf{0.74} \\
\addlinespace[2pt]
Waymo & 1 & 0.347 & 0.233 & 1.66 \\
& 2 & 0.279 & 0.200 & 1.42 \\
& 4 & \textbf{0.247} & \textbf{0.183} & \textbf{1.24} \\
\midrule
All & 1 & 0.351 & 0.231 & 1.58 \\
& 2 & 0.273 & 0.192 & 1.33 \\
& 4 & \textbf{0.230} & \textbf{0.169} & \textbf{1.15} \\
\bottomrule
\end{tabular*}
\end{table}

\subsubsection{Auxiliary Loss}
This experiment aims to verify if the auxiliary loss prevents the network from over-correcting a calibrated input. We train two end-to-end networks for 30 epochs on 10\% of the training frames, one with and one without $L_{\text{auxiliary}}$. All other settings are the same. For the calibrated input, we evaluate every fifth validation window (2,494 in total). To investigate small miscalibrations, we scale the perturbation ranges to 2\%, 5\%, 10\%, and 100\% and evaluate every 20th window (625 in total).

\Cref{tab:auxiliary_loss} shows that the network trained without the auxiliary loss changes the rotation of a calibrated input by $0.218^\circ$ on average, compared to $0.078^\circ$ with the auxiliary loss. The auxiliary loss reduces the errors on all three datasets and for perturbation ranges of up to 10\%. For the full range, the errors are comparable.
\begin{table}[!t]
\caption{MAE with and without auxiliary loss.}
\label{tab:auxiliary_loss}
\centering\small
\begin{tabular*}{\columnwidth}{@{\extracolsep{\fill}}lcccccc@{}}
\toprule
& \multicolumn{3}{c}{Rotation [$^\circ$]} & \multicolumn{3}{c@{}}{Translation [cm]} \\
\cmidrule(lr){2-4}\cmidrule(l){5-7}
& Input & Off & On & Input & Off & On \\
\midrule
\multicolumn{7}{@{}l}{Calibrated input, 2,494 windows} \\
KITTI & 0 & 0.165 & \textbf{0.054} & 0 & 1.55 & \textbf{1.16} \\
nuScenes & 0 & 0.223 & \textbf{0.074} & 0 & 1.77 & \textbf{0.50} \\
Waymo & 0 & 0.223 & \textbf{0.082} & 0 & 1.86 & \textbf{0.48} \\
All & 0 & 0.218 & \textbf{0.078} & 0 & 1.82 & \textbf{0.54} \\
\midrule
\multicolumn{7}{@{}l}{Scaled perturbation range, all datasets, 625 windows} \\
2\% & 0.051 & 0.226 & \textbf{0.096} & 0.25 & 1.81 & \textbf{0.70} \\
5\% & 0.126 & 0.227 & \textbf{0.121} & 0.63 & 1.81 & \textbf{0.94} \\
10\% & 0.253 & 0.229 & \textbf{0.158} & 1.25 & 1.88 & \textbf{1.35} \\
100\% & 2.526 & \textbf{0.227} & 0.233 & 12.53 & \textbf{2.33} & 2.34 \\
\bottomrule
\end{tabular*}
\end{table}

\subsubsection{Attention Loss}
This experiment aims to verify if the camera--LiDAR correspondences result from the attention loss. We train the network without $L_{\text{attention}}$ and compare it to the network from the previous experiment that uses all loss functions. All other settings are the same. We evaluate the 24 frames of \Cref{tab:supported_attribution} using the correspondence criterion from \Cref{subsubsec:correspondence} and average the percentage of correct matches over the three branches.

\subsection{Inference Time}
We measure the inference time of the combined network on 200 evenly spaced four-frame validation windows per dataset. We use a GeForce RTX 2080 Ti (11~GB) with 16-bit floating-point precision and one thread of an AMD Ryzen 7 7700 CPU. We process the four frames sequentially and exclude the time for loading the data.

\begin{figure}[!t]
  \centering
  \includegraphics[width=\columnwidth]{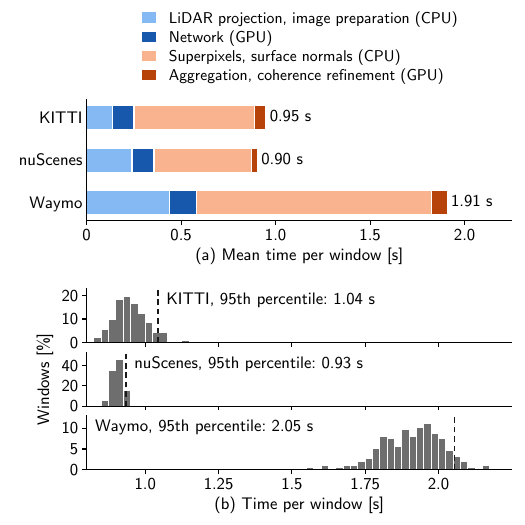}
  \caption{Inference time per four-frame window. (a) Mean time of each processing step. (b) Distribution over 200 windows per dataset. The dashed line marks the 95th percentile.}
  \label{fig:inference_time}
\end{figure}

The mean and standard deviation of the total time are $0.95\pm0.05$~s on KITTI, $0.90\pm0.02$~s on nuScenes, and $1.91\pm0.10$~s on Waymo. \Cref{fig:inference_time} shows that the extraction of superpixels and surface normals for the coherence refinement accounts for 57\% to 67\% of the total time. The time for the superpixels increases with the image resolution (48~ms per frame on KITTI and 184~ms on Waymo), whereas the time for the surface normals and clusters increases with the number of LiDAR points in the camera's field of view (23~ms for 3,600 points on nuScenes and 107~ms for 21,400 points on KITTI). The network processes the four frames in 0.11~s to 0.14~s on average.

The frames of a window are at least 4.5~s apart on KITTI and Waymo, whereas processing a window takes at most 2.17~s. Since we assume that the calibration drifts slowly in comparison, we aim for online, but not real-time calibration. Therefore, continuous self-calibration during vehicle operation is feasible on the tested hardware.

\hypersetup{urlcolor=black}